\documentclass[10pt,twocolumn,letterpaper]{article}
\usepackage[T1]{fontenc}
\PassOptionsToPackage{table}{xcolor}

\usepackage[pagenumbers]{cvpr}

\usepackage{graphicx}
\usepackage{caption}
\usepackage{tabularx}
\usepackage{placeins}

\definecolor{cvprblue}{rgb}{0.21,0.49,0.74}
\definecolor{oursbg}{RGB}{221,235,247}
\definecolor{refbg}{RGB}{240,242,245}
\usepackage[
    pagebackref,
    breaklinks,
    colorlinks,
    allcolors=cvprblue
]{hyperref}

\title{
    GraftGS: Grafting Gaussians by Shape Inheritance and
    Color Harmonization for 3D Scene Inpainting
}

\author{
    Ming Yang\textsuperscript{1,*}\quad
    Yaoxing Wang\textsuperscript{1,*}\quad
    Shuohui Shi\textsuperscript{2,*}\\
    Jiaxu Tian\textsuperscript{1}\quad
    Chaowei Wang\textsuperscript{1}\quad
    Jingjun Sun\textsuperscript{1}\quad
    Shan Gao\textsuperscript{1,\ensuremath{\dagger}}\\[0.3em]
    {\normalsize\textsuperscript{1}Northwestern Polytechnical University}\quad
    {\normalsize\textsuperscript{2}Chang'an University}\\[0.3em]
    {\small\textsuperscript{*}Equal contribution.\quad
    \textsuperscript{\ensuremath{\dagger}}Corresponding author:
    \href{mailto:gaoshan@nwpu.edu.cn}{\nolinkurl{gaoshan@nwpu.edu.cn}}}\\[0.3em]
    {\normalsize Project page: \url{https://jaketec-git.github.io/GraftGS/}}
}

\hypersetup{
    pdftitle={GraftGS: Grafting Gaussians by Shape Inheritance and Color Harmonization for 3D Scene Inpainting},
    pdfauthor={Ming Yang, Yaoxing Wang, Shuohui Shi, Jiaxu Tian, Chaowei Wang, Jingjun Sun, Shan Gao},
    pdfsubject={3D scene inpainting},
    pdfkeywords={3D Gaussian Splatting, scene inpainting, shape inheritance, color harmonization}
}

\makeatletter
\patchcmd{\@maketitle}{\vskip .375in}{\vskip 0pt}{}{\PackageError{graftgs}{Title spacing patch failed}{}}
\patchcmd{\@maketitle}{\vspace*{24pt}}{\vspace*{12pt}}{}{\PackageError{graftgs}{Author spacing patch failed}{}}
\makeatother

\begin{document}
\raggedbottom

\twocolumn[{%
    \renewcommand\twocolumn[1][]{#1}%
    \maketitle
    \begin{minipage}{\textwidth}
        \centering
        \includegraphics[width=0.96\textwidth]
            {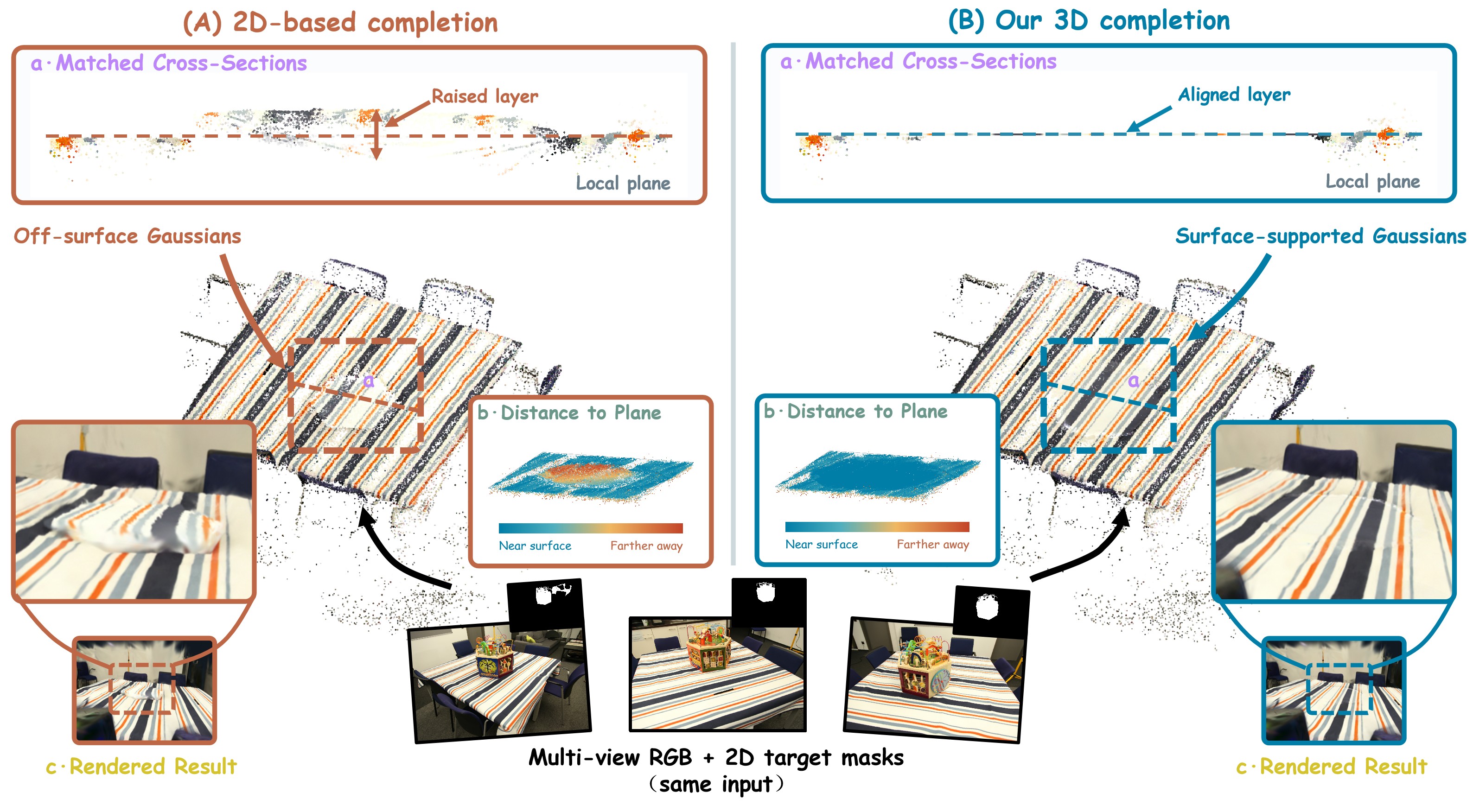}
        \captionsetup{hypcap=false}
        \captionof{figure}{
            \textbf{Surface-supported 3D scene inpainting with GraftGS.}
            The 2D-based completion (A) shows off-surface Gaussians
            and distorted textures; GraftGS (B) reduces these artifacts.
            (a) Matched cross-sections show the raised layer in (A) and
            the surface-aligned layer in (B).
            (b) Colors indicate distance to the same local support plane,
            from blue (near) to red (far).
            (c) Rendered crops show the corresponding texture continuity,
            highlighting the relationship between surface placement and appearance.
        }
        \label{fig:teaser}
    \end{minipage}
    \vspace{0.8em}
}]

\begin{abstract}
3D scene inpainting aims to integrate completed backgrounds with the surrounding geometry and appearance.
Yet underconstrained Gaussians can produce floating artifacts, while localized dark patches disrupt appearance continuity.
Direct color smoothing also risks suppressing texture contrast.
We propose GraftGS, based on the insight that Gaussians on the same local surface share their shape but not their color.
Shape Inheritance transfers shape priors from compatible retained Gaussians for constrained Geometric Adaptation, while Color Harmonization coordinates additive color increments over a surface graph with geometry held fixed.
Photometric and reference-detail supervision guide brightness correction and texture fitting.
Regularizing increments avoids directly smoothing existing texture colors.
The optimized Gaussians support native novel-view rendering without image post-processing.
Experiments on Inpaint360 and 360-USID demonstrate the effectiveness of GraftGS in producing geometrically coherent completions with harmonized colors.

\end{abstract}

\section{Introduction}
\label{sec:intro}

Removing objects from a 3D scene and completing the background behind them is a fundamental editing operation, with applications in virtual environment design, immersive visualization and digital content creation.
Given the recent progress of image inpainting priors and 3D Gaussian Splatting (3DGS)~\cite{kerbl2023gaussians}, it has become possible to lift completed images into a shared 3D representation and render the edited scene from novel views~\cite{mirzaei2023spinnerf,weber2024nerfiller,huang2025dgic,wang2024gscream}.
However, a completed region must agree with its surroundings in both geometry and appearance from every viewpoint, not just in images.
A straightforward idea is to back-project completed depth into new Gaussians and fit them to the inpainted images, as in GPGS~\cite{lee2026gpgs}, which further completes the scene and refines the projected images.
However, such methods often leave visible seams: new Gaussians float above the true surface, textures are stretched, and dark patches remain in the completed region (Figs.~\ref{fig:teaser} and~\ref{fig:qualitative_comparison}).
The key reason is that new Gaussians are fitted to image evidence independently of the retained scene: completed depth fixes their centers but not their shapes, and since shape, opacity, and color jointly determine each pixel, a wrong shape can be compensated by a wrong color and vice versa.

In this paper, we aim to let new Gaussians grow out of the retained scene instead of being fitted in isolation.
We start from a simple yet insightful observation: Gaussians on the same local surface share their shape, but not their color.
We introduce it with three cases.
First, Gaussians reconstructing a flat or smoothly curved surface tend to be flattened along its normal with similar scales, so a nearby retained Gaussian on the same surface is a reliable shape prior for a new one.
Second, neighboring Gaussians on the same surface can still carry very different colors, \eg, the stripes of a pavement, so directly smoothing their colors would erase texture.
Third, the brightness mismatch between completed and retained regions tends to vary slowly along a surface, so neighbors can share a color \emph{correction} even when they do not share a color.
These observations tell us what a new Gaussian should inherit from its surroundings, namely its shape and a smooth color correction, and what it should keep on its own, namely its texture.

\begin{figure*}[t]
    \centering
    \includegraphics[width=\textwidth]
        {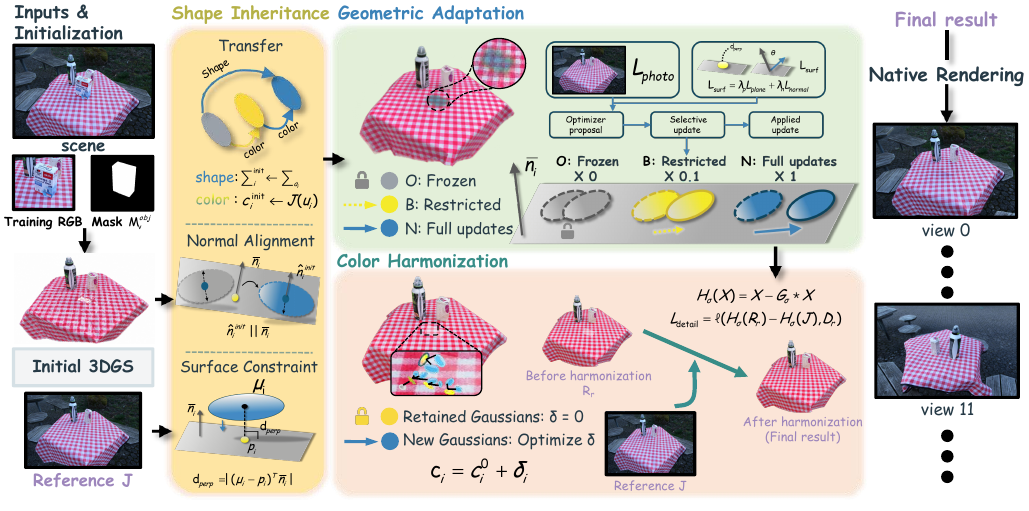}
    \caption{
    \textbf{Overview of GraftGS.}
    GraftGS grafts new Gaussians onto the retained scene through
    \emph{Shape Inheritance} and \emph{Color Harmonization}.
    Shape Inheritance transfers compatible background shape priors
    to guide subsequent geometric fitting.
    \emph{Geometric Adaptation} combines photometric fitting
    $\mathcal{L}_{\mathrm{photo}}$ and soft surface constraints
    $\mathcal{L}_{\mathrm{surf}}$ with selective updates:
    $\mathcal{O}$ is frozen, $\mathcal{B}$ receives restricted updates,
    and $\mathcal{N}$ receives full updates.
    Color Harmonization optimizes additive color increments over a
    fixed surface graph under photometric and reference-detail
    supervision, keeping geometry and retained Gaussians fixed.
}
    \label{fig:pipeline_overview}
\end{figure*}

Building upon this insight, we introduce \textbf{GraftGS}, a framework that grafts new Gaussians onto the retained scene, much as a scion is grafted onto a rootstock (Fig.~\ref{fig:pipeline_overview}).
We introduce \emph{Shape Inheritance}, which assigns each new Gaussian a nearby retained donor with a compatible orientation, offset, and distance, and copies the donor's scale and rotation as local shape priors.
For example, a new Gaussian filling a hole in a paved floor inherits the flat, disk-like shape of an adjacent paving Gaussian, instead of an arbitrarily oriented ellipsoid that may protrude from the ground.
\emph{Geometric Adaptation} then fits the images while soft surface constraints keep inherited Gaussians on their support planes and selective updates protect the retained scene.
Then we turn the second and third observations into \emph{Color Harmonization}: with geometry fixed, we optimize additive color increments for new Gaussians and smooth only these increments over a surface graph anchored by retained Gaussians, under photometric and reference-detail supervision.
All corrections are stored in Gaussian parameters, so novel views are rendered natively.

We evaluate GraftGS on two challenging benchmarks, Inpaint360~\cite{wang2026inpaint360gs} and 360-USID~\cite{wu2025aurafusion360}.
GraftGS achieves the best PSNR, SSIM, and LPIPS among eight compared methods; relative to the strongest baseline, it improves PSNR by 5.3\% and 3.9\% and reduces LPIPS by 27.1\% and 12.5\% on the two benchmarks, respectively.
Ablations confirm that Shape Inheritance, Geometric Adaptation, and Color Harmonization each contribute to the final quality.

In summary, our main contributions are as follows:
\begin{enumerate}
\setlength{\itemsep}{0pt}
\setlength{\parsep}{0pt}
\setlength{\parskip}{1pt}
    \item \textbf{Shape Inheritance with Geometric Adaptation:} we transfer their
    shapes from geometrically compatible retained Gaussians to new Gaussians and
    keep them anchored on the surface during image fitting through soft surface
    constraints and selective updates.
    \item \textbf{Color Harmonization:} we correct new Gaussians with per-Gaussian
    additive color increments smoothed over the local surface graph, removing
    brightness mismatches without smoothing high-frequency texture colors.
    \item \textbf{Superior performance:} GraftGS consistently outperforms existing
    methods on both Inpaint360 and 360-USID in PSNR, SSIM, and LPIPS, and renders
    spatially consistent completions across novel views.
\end{enumerate}

\section{Related Work}
\label{sec:related_work}

\noindent\textbf{3D Scene Inpainting}
Image inpainting~\cite{suvorov2022lama,lugmayr2022repaint} and diffusion-based editing~\cite{rombach2022ldm,meng2022sdedit} provide image priors for scene manipulation with NeRF~\cite{mildenhall2020nerf} and 3D Gaussian Splatting~\cite{kerbl2023gaussians}.
Image-guided editing~\cite{haque2023instructnerf,wu2024gaussctrl} and object grouping~\cite{ye2024gaussiangrouping} enable scene modification, while SPIn-NeRF and NeRFiller lift image completions into shared radiance fields~\cite{mirzaei2023spinnerf,weber2024nerfiller}.
Diffusion priors further guide geometry and appearance~\cite{chen2024mvipnerf,wang2024innerf360}, and reference guidance controls completion content~\cite{mirzaei2023reference,mirzaei2024reffusion,seo2026repaintgs}.
InFusion, 3DGIC, and AuraFusion360 incorporate depth and visibility cues~\cite{liu2024infusion,huang2025dgic,wu2025aurafusion360}; Inpaint360GS~\cite{wang2026inpaint360gs} exploits object identities and virtual views.
DiGA3D and PAInpainter improve cross-view propagation~\cite{pan2025diga3d,cheng2025painpainter}, while CoIn~\cite{kim2026coin} couples image inpainting and Gaussian refinement.
GPGS~\cite{lee2026gpgs} adapts Point-MAE~\cite{pang2022pointmae} for point-cloud completion and refines projected images to correct brightness and texture artifacts before Gaussian fine-tuning.
These approaches incorporate image-space guidance into 3D optimization; the recent WINGS preprint~\cite{lallouet2026wings} explores 3D-native generative priors.
Inspired by GPGS, GraftGS focuses on grafting new Gaussians through Shape Inheritance and Color Harmonization.

\noindent\textbf{Geometric Guidance and Gaussian Reuse}
Surface representations and regularization improve Gaussian geometry~\cite{guedon2024sugar,huang2024twodgs,chen2025pgsr,dai2024surfels,yu2024gof}, while anchors organize local primitives~\cite{lu2024scaffoldgs}.
GScream~\cite{wang2024gscream} combines depth-guided geometric fitting with Gaussian feature exchange.
GS-RoadPatching~\cite{chen2025gsroadpatching} searches reconstructed regions for Gaussian patches and performs substitution and fusion.
Our Shape Inheritance transfers compatible background shape parameters to new Gaussians, whose Geometric Adaptation is guided by soft surface constraints and selective updates.

\noindent\textbf{Color Harmonization and Detail Preservation}
Multiscale blending~\cite{burt1983spline}, gradient-domain editing~\cite{perez2003poisson}, and texture seam leveling~\cite{lempitsky2007seamless,waechter2014color} reconcile appearance boundaries.
Appearance factorization and bilateral processing address photometric variation~\cite{martinbrualla2021nerfw,wang2024bilateral}, while SeamlessNeRF and 3D Gaussian Stitching harmonize shared 3D representations~\cite{gong2023seamlessnerf,gao2025gaussianstitching}.
GOR-IS~\cite{zhao2026goris} models intrinsic appearance and light transport; the recent 3DTexMOR preprint~\cite{guang2026texmor} performs completion in a shared texture space.
Color propagation and graph regularization support spatial coordination~\cite{levin2004colorization,zhu2003harmonic,shuman2013graphsignals}.
Frequency objectives address reconstruction detail~\cite{jiang2021ffl,zhang2024fregs,ni2024fdl}, while Mip-Splatting~\cite{yu2024mipsplatting} controls sampling artifacts.
With geometry fixed, our Color Harmonization regularizes additive Gaussian color increments over a surface graph under photometric and reference-detail supervision, smoothing the corrections rather than the colors themselves.
The corrections are stored in Gaussian parameters for native rendering.

\section{Method}
\label{sec:method}

\subsection{Problem Setup and Overview}
\label{sec:method_overview}

Given posed training images $\{I_v\}$, object masks $M_v^{\mathrm{obj}}$, a reconstructed 3DGS scene, and a separately supplied object-free reference $J$ at camera $r$, GraftGS removes the object and completes the background with geometry and appearance compatible with the surrounding scene across viewpoints.
Each Gaussian has center $\mu_i$, covariance $\Sigma_i$, opacity $\alpha_i$, and spherical-harmonic (SH) coefficients $\mathbf f_i$, whose zeroth-order (DC) term encodes view-independent color.
Scene parameters $\Theta$ render differentiably as $R_v(\Theta)$ at camera $v$~\cite{kerbl2023gaussians}.
\emph{Retained} Gaussians remain after object removal; \emph{new} Gaussians fill the missing background.

\noindent\textbf{Initialization.}
Inspired by GPGS~\cite{lee2026gpgs}, we obtain the retained scene, completed reference depth $\widehat{D}_r$, and image supervision through object removal, point-cloud completion, and projected-image refinement.
Object masks come from the datasets; SAM~3~\cite{carion2026sam3} generates the reference-hole mask $M_r^{\mathrm{hole}}$ for initialization and reference supervision.
After any nearest-neighbor resizing, masks are binarized at gray values $>127$ and fixed during optimization.
New centers are back-projected from $\widehat{D}_r$ within the undilated hole mask; a dilated copy serves projection preparation.

\noindent\textbf{Overview.}
GraftGS grafts new Gaussians onto the retained scene (Fig.~\ref{fig:pipeline_overview}).
\emph{Shape Inheritance} (Sec.~\ref{sec:surface_anchoring}) transfers shape parameters from compatible retained Gaussians to new primitives and records their local support planes.
\emph{Geometric Adaptation} (Sec.~\ref{sec:gaussian_adaptation}) encourages surface alignment during image fitting through soft constraints and selective updates.
\emph{Color Harmonization} (Sec.~\ref{sec:appearance_refinement}) then fixes geometry and retained Gaussians while coordinating additive color increments over a surface graph.

\subsection{Shape Inheritance}
\label{sec:surface_anchoring}

\noindent\textbf{Motivation.}
Completed depth locates the centers of new Gaussians but leaves their anisotropic scales and orientations underconstrained.
A Gaussian can therefore fit the training images while floating above thesurrounding surface.
Compatible retained Gaussians already encode suitable local shapes, which we transfer to new primitives.

\noindent\textbf{Selecting a compatible donor.}
We estimate unit normals $\nu_i$ from local depth neighborhoods, rejecting degenerate normals and sharp depth changes.
Each valid new center queries its eight nearest retained Gaussians.
For candidate $j$, let $\widehat n_j$ denote its unit shortest-axis direction (normal proxy) and $s_j^{\max}$ its largest axis scale.
Compatibility requires
\begin{equation}
\begin{aligned}
    |\nu_i^\top\widehat n_j|&>0.8,\\
    |(\mu_i-\mu_j)^\top\widehat n_j|
        &<\max(3s_j^{\max},10^{-3}),\\
    \|\mu_i-\mu_j\|_2&<12s_j^{\max},
\end{aligned}
\label{eq:surface_compatibility}
\end{equation}
These conditions select candidates with similar orientations, close proximity to the same local plane, and sufficiently small spatial separation to share shape support.
Using absolute normal agreement makes compatibility independent of normal sign, so equivalent surface normals with opposite signs do not lead to inconsistent donor selection.
Among these candidates, the nearest becomes donor $a_i$.

\noindent\textbf{Transferring shape.}
The new Gaussian inherits the donor's scales and rotation,
\begin{equation}
    \Sigma_i^{\mathrm{init}}\leftarrow\Sigma_{a_i},
    \label{eq:shape_inheritance}
\end{equation}
while keeping its back-projected center.
DC coefficients are initialized by applying \texttt{RGB2SH} to corresponding pixels in $J$, resized to the working resolution; higher-order SH coefficients are initialized to $0.25$ times the donor's.
The support plane uses $p_i=\mu_{a_i}$ and normal $\bar n_i$ along the donor's shortest axis; compatible retained Gaussians use their own initial centers and normal proxies.
Planes remain fixed during Geometric Adaptation. Unmatched new Gaussians skip shape transfer and receive no support plane.
Shape is inherited from the surrounding surface, while DC color remains reference-guided; sharing geometric support therefore does not require sharing the same texture color.

\subsection{Geometric Adaptation}
\label{sec:gaussian_adaptation}

\noindent\textbf{Motivation.}
Unconstrained image fitting can displace or tilt inherited shapes, while gradients from the completed region can disturb the well-reconstructed scene.
Geometric Adaptation maintains local support through soft surface constraints and controls changes to retained Gaussians through selective updates.
Shape Inheritance supplies an initial covariance, whereas Geometric Adaptation constrains how the initialized primitives change under image supervision; the inherited parameters are not permanently frozen.

\noindent\textbf{Selective updates.}
Compatible retained Gaussians form boundary group $\mathcal B$, other retained Gaussians form protected group $\mathcal O$, and new Gaussians form $\mathcal N$.
For Gaussian parameters $\theta_i$, we scale the optimizer-proposed displacement $\Delta\theta_i$ as $\theta_i\leftarrow\theta_i+\eta_i\Delta\theta_i$, with $\eta_i=0$, $0.1$, and $1$ for $\mathcal O$, $\mathcal B$, and $\mathcal N$, respectively.
$\mathcal O$ is excluded from cloning, splitting, and pruning; topology changes preserve group identities and local support.
New Gaussians receive full updates, boundary Gaussians adapt more conservatively, and the protected remainder of the retained scene stays fixed.

\noindent\textbf{Surface constraints.}
For reliably supported new and compatible retained Gaussians $\mathcal R$, we penalize normal displacement and tilt relative to the fixed plane $(p_i,\bar n_i)$, using current shortest-axis direction $\widehat n_i$:
\begin{equation}
\begin{aligned}
    \mathcal L_{\mathrm{surf}}
    =\frac{1}{|\mathcal R|}\sum_{i\in\mathcal R}
    \big[&\lambda_p|(\mu_i-p_i)^\top\bar n_i|\\
    &+\lambda_n(1-|\widehat n_i^\top\bar n_i|)\big],
\end{aligned}
\label{eq:surface_loss}
\end{equation}
where $(\lambda_p,\lambda_n)=(0.1,0.005)$, and an empty support set contributes zero.
The constraint is soft and leaves tangential motion free, allowing texture alignment within the surface; unmatched Gaussians receive image supervision alone.

\noindent\textbf{Objective.}
We optimize $\mathcal L_{\mathrm{photo}}+\mathcal L_{\mathrm{surf}}$, where
$\mathcal L_{\mathrm{photo}}=0.8\mathcal L_1^w+0.2\mathcal L_{1-\mathrm{SSIM}}^w$ simultaneously fits the observed background and the valid projected-reference appearance.
Per-pixel weights $w$ account for projection support, visibility, and camera-sampling validity; SSIM uses fully valid $11\times11$ windows and $1-\mathrm{SSIM}$ without division by two.
After 3,000 updates, with $\mathcal L_{\mathrm{surf}}$ activated after the first 500, we obtain the geometrically adapted model $\Theta^0$.
This geometry directly defines the subsequent color graph, so Geometric Adaptation influences both the final rendered surface and where appearance corrections can be shared.

\subsection{Color Harmonization}
\label{sec:appearance_refinement}

\noindent\textbf{Motivation.}
Completed regions can retain brightness or color mismatches after geometric fitting.
Such mismatches may vary smoothly across a surface whose texture contains sharp color changes.
We therefore coordinate additive corrections among compatible Gaussians rather than directly smoothing their colors, allowing coherent brightness changes without penalizing existing texture contrast.

\noindent\textbf{Additive color increments.}
For a new Gaussian in $\Theta^0$, let $c_i^0$ and $\mathbf f_{i,\mathrm{DC}}^0$ denote its RGB-equivalent DC color and SH DC coefficients.
We optimize a three-dimensional increment $\delta_i$,
\begin{equation}
    c_i=c_i^0+\delta_i,\qquad \delta_i^{(0)}=0,
    \label{eq:color_correction}
\end{equation}
implemented as $\mathbf f_{i,\mathrm{DC}}=\mathbf f_{i,\mathrm{DC}}^0+\delta_i/Y_{00}$ with $Y_{00}=1/\sqrt{4\pi}$.
Zero initialization preserves the geometrically adapted rendering at the start of Color Harmonization, so optimization learns the subsequent corrections.
Only new Gaussians' DC coefficients change; centers, covariances, opacities, higher-order SH coefficients, topology, and all retained parameters remain fixed.
Retained Gaussians have zero increments.

\noindent\textbf{Surface graph.}
To restrict correction sharing to compatible surface layers, we build a sparse graph over reliably supported new Gaussians and nearby retained Gaussians projecting to valid background pixels outside the dilated reference object mask.
Each node queries up to 16 nearest neighbors; candidate pairs must satisfy Eq.~\eqref{eq:surface_compatibility} bidirectionally at $\Theta^0$ with stored support normals for the query and covariance-axis normals for the candidate.
Let $h_i$ be the farthest queried neighbor distance, lower-bounded by $10^{-6}$.
Pairs with $\|\mu_i-\mu_j\|_2\leq3\min(h_i,h_j)$ form undirected edges $\mathcal E$, each involving at least one new Gaussian, with fixed weights $w_{ij}=\exp(-\|\mu_i-\mu_j\|_2^2/(2h_i h_j))$.
Graph coupling penalizes neighboring increment differences~\cite{shuman2013graphsignals},
\begin{equation}
    \mathcal L_{\mathrm{graph}}=
    \frac{\sum_{(i,j)\in\mathcal E}w_{ij}
    \|\delta_i-\delta_j\|_2^2}
    {3\sum_{(i,j)\in\mathcal E}w_{ij}+\epsilon}.
    \label{eq:graph_loss}
\end{equation}

\noindent\textbf{Supervision.}
Let $V_v$ denote the valid camera-sampling support and $K_v=V_v(1-\operatorname{dilate}_{5\times5}(M_v^{\mathrm{obj}}))$ the background support.
Photometric supervision consists of $\mathcal L_{\mathrm{obs}}$ and $\mathcal L_{\mathrm{ref}}$, mean absolute RGB errors of the corrected rendering $R_v(\delta)$ against training images on $K_v$ and against $J$ on the valid reference hole $V_rM_r^{\mathrm{hole}}$, respectively.
To complement brightness supervision, we constrain texture and edges using Gaussian high-pass residuals $H_\sigma(X)=X-G_\sigma*X$:
\begin{equation}
    \mathcal L_{\mathrm{detail}}=
    \ell\big(H_\sigma(R_r(\delta))-H_\sigma(J),D_r\big),
    \label{eq:detail_loss}
\end{equation}
where $\ell(E,M)$ is the mean absolute RGB residual over a binary mask $M$, $G_\sigma$ is a $13\times13$ Gaussian kernel with $\sigma=2$ pixels applied before masking, and $D_r$ selects reference-hole pixels with fully valid filtering neighborhoods.
The full objective is
\begin{equation}
\begin{aligned}
    \mathcal L_{\mathrm{app}}={}&
    \mathcal L_{\mathrm{obs}}+\mathcal L_{\mathrm{ref}}
    +\lambda_g\mathcal L_{\mathrm{graph}}\\
    &+\lambda_h\mathcal L_{\mathrm{detail}}
    +\lambda_a\mathcal L_{\mathrm{amp}},
\end{aligned}
\label{eq:total_refinement}
\end{equation}
where $\mathcal L_{\mathrm{amp}}$ averages squared color increments over newGaussians and RGB channels to limit the overall correction magnitude, and $(\lambda_g,\lambda_h,\lambda_a)=(1,1,0.01)$.
We use a hyperparameter $\epsilon=10^{-8}$ for graph and masked-error normalization;
empty graphs or masks contribute zero.
A fresh Adam optimizer performs 500 updates at learning rate
$5\times10^{-4}$, each using one scheduled training view and the reference view; each stage retains its final checkpoint.

By coupling increments rather than absolute colors, the graph allows neighboring Gaussians to retain distinct texture colors while receiving similar corrections; retained nodes with zero increments anchor adjacent corrections to the unchanged scene and discourage drift near the completion boundary.
The final model $\Theta^\star$ stores these corrections in Gaussian parameters for native novel-view rendering without image post-processing.

\begin{figure}[!t]
    \centering
    \includegraphics[width=\columnwidth]
        {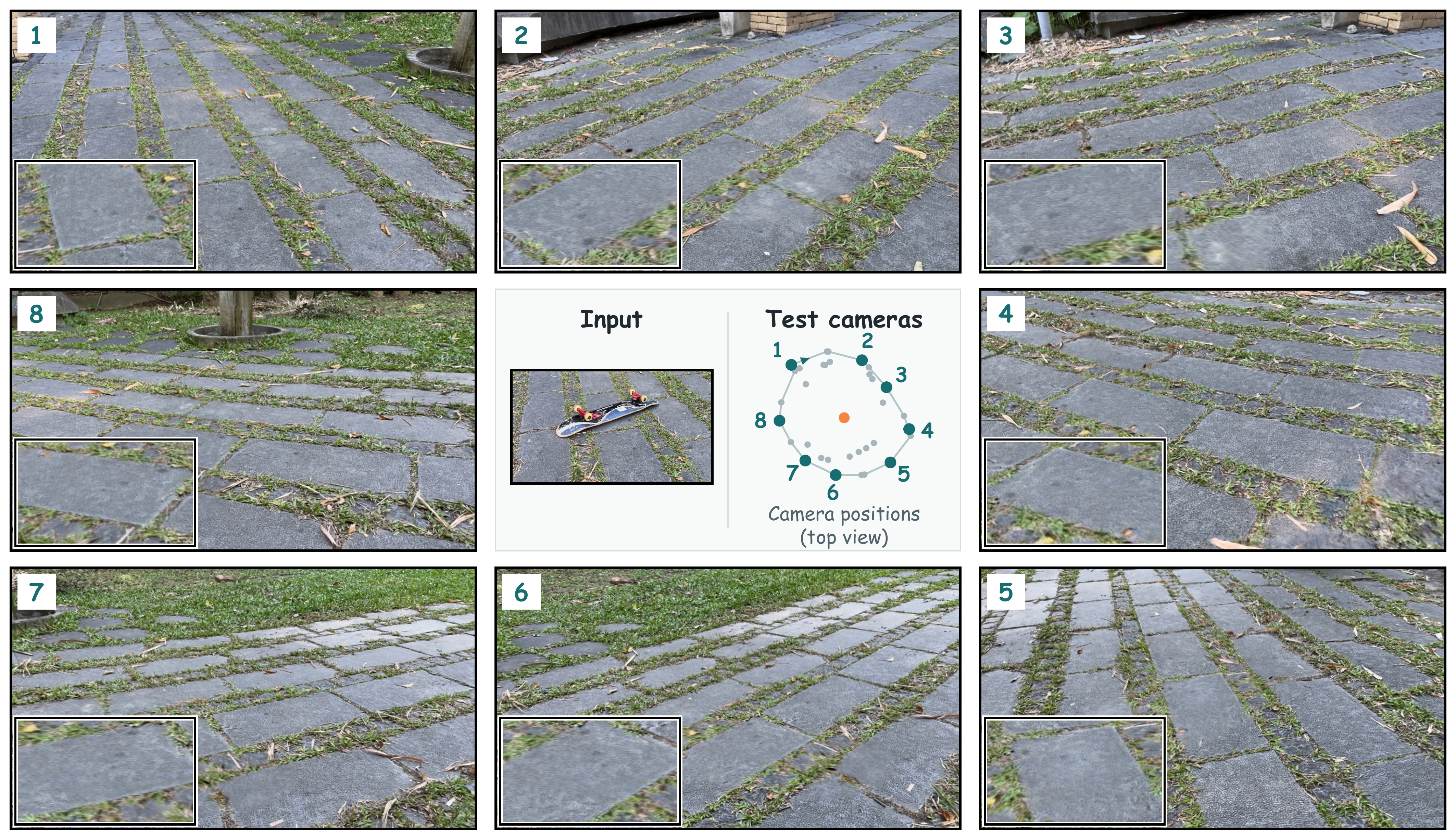}
    \caption{
        \textbf{Multi-view consistency on \textit{skateboard} (360-USID).}
        Eight test views show the completed background after skateboard
        removal. Numbers match the camera positions in the central
        diagram; insets highlight local completion details.
    }
    \label{fig:usid_skateboard_multiview}
\end{figure}

\begin{figure*}[t]
    \centering
    \includegraphics[width=\textwidth]
        {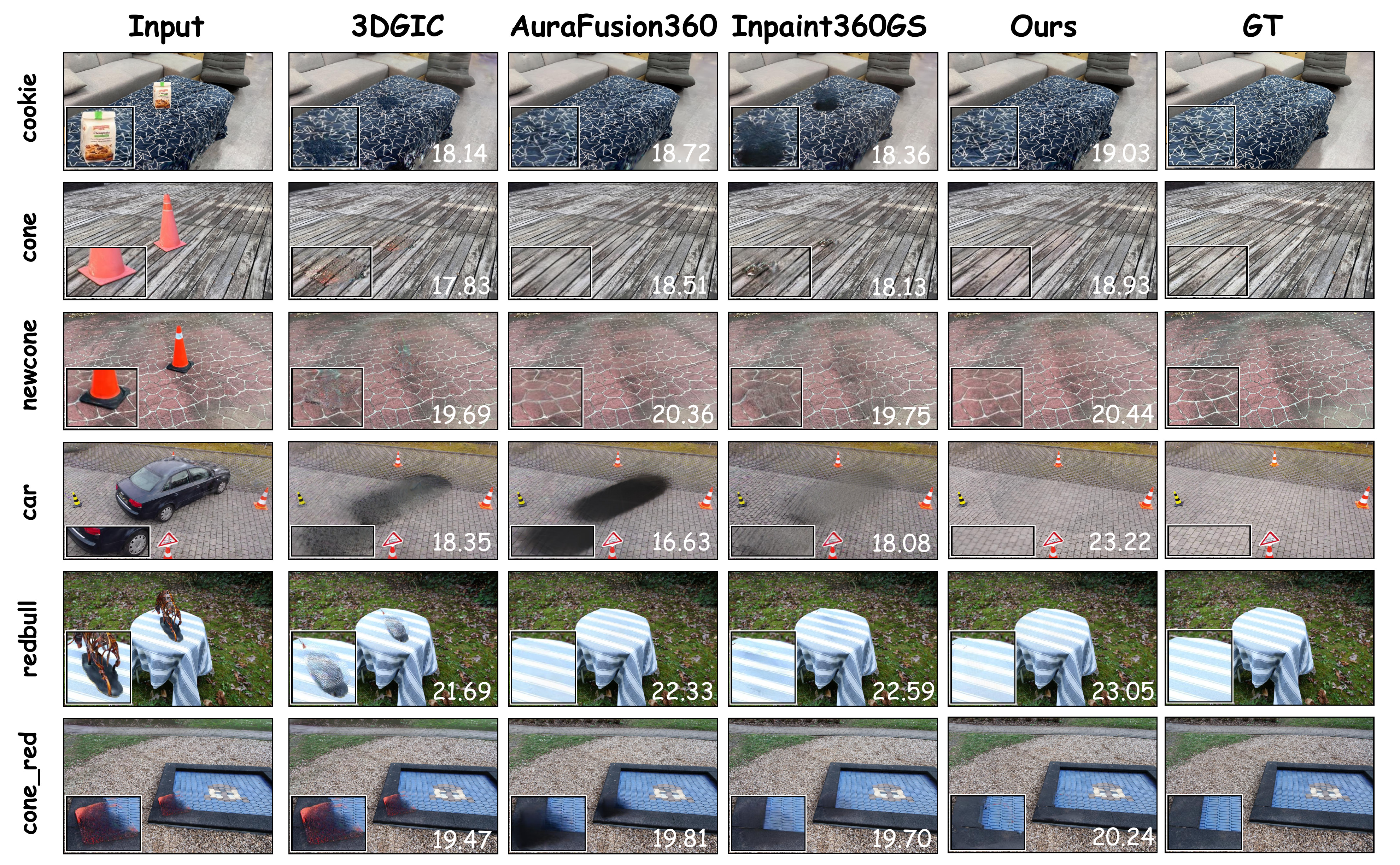}
    \caption{
        \textbf{Qualitative comparisons on 360-USID and Inpaint360.}
        The top and bottom three rows show 360-USID and Inpaint360,
        respectively. Insets highlight completion artifacts, texture
        continuity, and color transitions, including dark patches and
        interrupted patterns on the completed surfaces.
        Numbers report scene-average full-image PSNR (dB, higher is better).
    }
    \label{fig:qualitative_comparison}
\end{figure*}

\section{Experiments}
\label{sec:experiments}

We answer three questions:
(i) does GraftGS improve 3D scene inpainting over existing methods;
(ii) does each component address the failure it is designed for; and
(iii) does Color Harmonization also improve the output of another
completion method under matched inputs?
\subsection{Experimental Setup}

\noindent\textbf{Datasets and metrics.}
We evaluate on Inpaint360~\cite{wang2026inpaint360gs} (11 scenes, 414 test views) and 360-USID~\cite{wu2025aurafusion360} (7 scenes, 230 test views), at half and provided resolution, respectively.
Inpaint360 uses the first object-free ground-truth view as reference $J$, excluded from evaluation; 360-USID provides a separate reference.
We report full-image PSNR, SSIM~\cite{wang2004ssim}, and LPIPS-Alex~\cite{zhang2018lpips}, averaging test views within each scene and then weighting scenes equally.

\noindent\textbf{Baselines and implementation.}
We compare with eight methods using their official implementations, with auxiliary inputs prepared according to each pipeline; all methods share test viewpoints and evaluation resolutions.
GraftGS uses the settings in Sec.~\ref{sec:method} on two RTX 4090 GPUs and renders directly from the final Gaussian models.
Within each ablation, variants share test cameras, resolutions, and bilinearly resized ground truth.
Further settings are provided in the supplementary material.

\subsection{Comparison with Existing Methods}

\noindent\textbf{Quantitative results.}
To answer (i), Table~\ref{tab:overall_comparison} shows that GraftGS achieves the best PSNR, SSIM, and LPIPS on both benchmarks.
Relative to the strongest baseline for each metric, it improves PSNR by 5.3\% and 3.9\%, SSIM by 3.1\% and 5.1\%, and reduces LPIPS by 27.1\% and 12.5\% on Inpaint360 and 360-USID, respectively.
The large LPIPS reduction suggests that the gains are not limited to average brightness but extend to structure and texture.
Compared with GPGS, GraftGS improves all three metrics on all 11 Inpaint360 scenes, with PSNR gains from 0.8\% on \textit{redbull} to 50.9\% on \textit{fruits} (per-scene results in the supplementary material).
Even on \textit{redbull}, the 19.7\% LPIPS reduction suggests perceptual improvements despite the modest PSNR gain.
The matched-reference control in Sec.~\ref{sec:matched_control} further isolates this gain under identical external inputs.

\begin{table*}[t]
    \centering
    \caption{\textbf{Quantitative comparison on Inpaint360 and 360-USID.}
    Full-image scores are averaged equally over scenes.
    $\uparrow$/$\downarrow$: higher/lower is better.
    Best and second-best results are \textbf{bold} and \underline{underlined}, respectively.}
    \label{tab:overall_comparison}
    \footnotesize
    \setlength{\tabcolsep}{6pt}
    \renewcommand{\arraystretch}{1.1}
    \begin{tabular}{lcccccc}
        \hline
        & \multicolumn{3}{c}{Inpaint360}
        & \multicolumn{3}{c}{360-USID} \\
        \cline{2-4}\cline{5-7}
        Method
        & PSNR $\uparrow$ & SSIM $\uparrow$ & LPIPS $\downarrow$
        & PSNR $\uparrow$ & SSIM $\uparrow$ & LPIPS $\downarrow$ \\
        \hline
        SPIn-NeRF~\cite{mirzaei2023spinnerf}~(CVPR~2023)
        & 18.67 & 0.4797 & 0.5096
        & 17.94 & 0.5059 & 0.4038 \\

        NeRFiller~\cite{weber2024nerfiller}~(CVPR~2024)
        & 20.65 & 0.6880 & 0.1896
        & 18.20 & 0.4948 & 0.3928 \\

        GScream~\cite{wang2024gscream}~(ECCV~2024)
        & 19.84 & 0.7275 & 0.3025
        & 16.35 & 0.5178 & 0.3794 \\

        3DGIC~\cite{huang2025dgic}~(CVPR~2025)
        & 21.51 & 0.7617 & 0.2047
        & 18.99 & 0.5295 & 0.2819 \\

        AuraFusion360~\cite{wu2025aurafusion360}~(CVPR~2025)
        & 21.76 & \underline{0.7852} & \underline{0.1835}
        & 18.42 & \underline{0.5458} & \underline{0.2604} \\

        Inpaint360GS~\cite{wang2026inpaint360gs}~(WACV~2026)
        & \underline{23.61} & 0.7771 & 0.2017
        & \underline{19.33} & 0.5073 & 0.2698 \\

        CoIn~\cite{kim2026coin}~(ECCV~2026)
        & 20.48 & 0.6336 & 0.4604
        & 18.52 & 0.4872 & 0.3341 \\

        \rowcolor{refbg}
        GPGS~\cite{lee2026gpgs}~(AAAI~2026)
        & 22.56 & 0.7741 & 0.2177
        & 18.49 & 0.4873 & 0.3249 \\

        \hline
        \rowcolor{oursbg}
        GraftGS (Ours)
        & \textbf{24.86} & \textbf{0.8093} & \textbf{0.1338}
        & \textbf{20.09} & \textbf{0.5735} & \textbf{0.2279} \\
        \hline
    \end{tabular}
\end{table*}

\noindent\textbf{Qualitative results.}
The visual results match the two failure modes discussed in Sec.~\ref{sec:intro}.
For geometry, Fig.~\ref{fig:teaser} shows that GraftGS places the completed
layer on the local support plane, whereas the 2D-based baseline produces a
visibly raised layer that distorts the projected stripes; this is the effect of
inherited shapes and surface constraints.
Constraining displacement and tilt reduces the freedom to explain image observations with elevated layers, helping retain texture alignment on the supported background during optimization.
For appearance, Fig.~\ref{fig:qualitative_comparison} shows that GraftGS removes
the dark patches in \textit{car} and \textit{cone\_red} while keeping the paving
and grating patterns, and yields consistently more continuous stripes and plank
boundaries in \textit{redbull} and \textit{cone}.
This is the intended, complementary behavior of Color Harmonization:
photometric supervision corrects brightness, while graph coupling of increments
and reference-detail supervision keep the texture.
The \textit{cookie} and \textit{newcone} examples further show that fine patterns
do not always match the ground truth.

\noindent\textbf{Novel-view consistency.}
Across eight test views in Fig.~\ref{fig:usid_skateboard_multiview}, the completed paving keeps consistent boundaries and appearance.
Color corrections are stored in shared Gaussian parameters rather than per-view images, so they carry across camera viewpoints through the same scene representation.
Fine texture remains slightly soft in some views.

\subsection{Ablation Studies}

To answer (ii), we ablate the geometric components and the Color Harmonization losses separately.

\begin{table}[!t]
    \centering
    \begingroup
    \centering
    \caption{\textbf{Ablation of geometric components.}
    Results are evaluated after Color Harmonization.}
    \label{tab:geometry_ablation}
    \footnotesize
    \setlength{\tabcolsep}{3pt}
    \renewcommand{\arraystretch}{1.05}
    \begin{tabular*}{\columnwidth}{@{\extracolsep{\fill}}lcccc@{}}
        \hline
        & \multicolumn{2}{c}{Inpaint360}
        & \multicolumn{2}{c}{360-USID} \\
        \cline{2-3}\cline{4-5}
        Variant
        & PSNR $\uparrow$ & LPIPS $\downarrow$
        & PSNR $\uparrow$ & LPIPS $\downarrow$ \\
        \hline
        w/o Shape Inheritance
        & 23.75 & 0.1428 & 19.02 & 0.2498 \\
        w/o Surface Constraints
        & 24.01 & 0.1407 & 19.12 & 0.2475 \\
        w/o Selective Updates
        & 23.90 & 0.1393 & 18.29 & 0.2523 \\
        \hline
        \rowcolor{oursbg}
        GraftGS
        & \textbf{24.86} & \textbf{0.1338} & \textbf{20.09} & \textbf{0.2279} \\
        \hline
    \end{tabular*}
    \par
    \endgroup
    \par\medskip
    \begingroup
    \centering
    \caption{\textbf{Ablation of Color Harmonization losses.}
    The first row reports $\Theta^0$ before Color Harmonization (zero color updates).
    D: photometric supervision ($\mathcal L_{\mathrm{obs}}+\mathcal L_{\mathrm{ref}}$); G: graph coupling of increments ($\mathcal L_{\mathrm{graph}}$); H: reference-detail supervision ($\mathcal L_{\mathrm{detail}}$).
    $\checkmark$/$\times$: enabled/disabled; Abs (DGH-Abs): G applied to absolute DC colors instead of increments.
    Best results are \textbf{bold}.}
    \label{tab:appearance_ablation}
    \footnotesize
    \setlength{\tabcolsep}{3pt}
    \renewcommand{\arraystretch}{1.05}
    \begin{tabular*}{\columnwidth}{@{\extracolsep{\fill}}ccccccc@{}}
        \hline
        \multicolumn{3}{c}{Loss terms}
        & \multicolumn{2}{c}{Inpaint360}
        & \multicolumn{2}{c}{360-USID} \\
        \cline{1-3}\cline{4-5}\cline{6-7}
        D & G & H
        & PSNR $\uparrow$ & LPIPS $\downarrow$
        & PSNR $\uparrow$ & LPIPS $\downarrow$ \\
        \hline
        \rowcolor{refbg}
        \multicolumn{3}{c}{$\Theta^0$}
        & 22.53 & 0.1569 & 18.39 & 0.2785 \\
        \hline
        $\checkmark$ & $\times$ & $\times$
        & 23.81 & 0.1451 & 19.08 & 0.2503 \\

        $\times$ & $\times$ & $\checkmark$
        & 23.81 & 0.1456 & 19.24 & 0.2503 \\

        $\checkmark$ & $\checkmark$ & $\times$
        & 24.51 & 0.1391 & 19.62 & 0.2404 \\

        $\checkmark$ & $\times$ & $\checkmark$
        & 24.55 & 0.1390 & 19.68 & 0.2499 \\

        $\times$ & $\checkmark$ & $\checkmark$
        & 24.51 & 0.1397 & 19.64 & 0.2325 \\
        \hline
        $\checkmark$ & $\mathrm{Abs}$ & $\checkmark$
        & 24.73 & 0.1359 & 19.89 & 0.2307 \\
        \hline
        \rowcolor{oursbg}
        $\checkmark$ & $\checkmark$ & $\checkmark$
        & \textbf{24.86} & \textbf{0.1338} & \textbf{20.09} & \textbf{0.2279} \\
        \hline
    \end{tabular*}
    \par
    \endgroup
\end{table}

\begin{figure*}[!t]
    \centering
    \includegraphics[width=\textwidth]{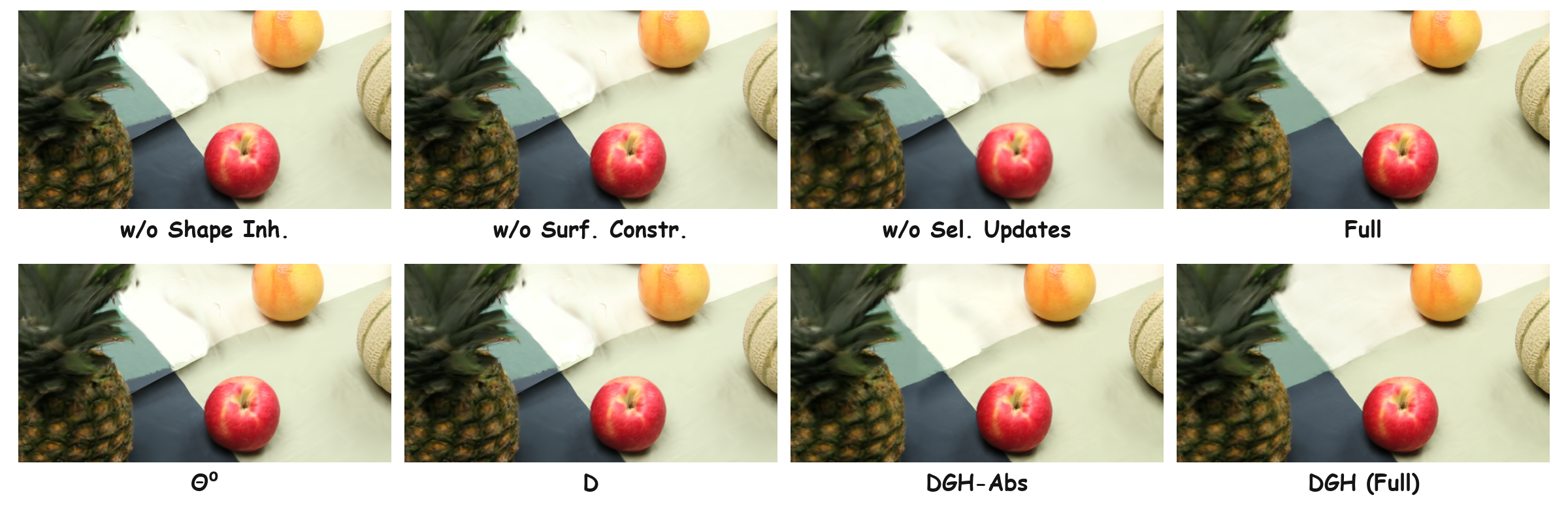}
    \caption{
        \textbf{Visual ablation of GraftGS.}
        Top: results without Shape Inheritance, surface constraints, or selective
        updates, followed by the full configuration. Variants are evaluated after
        Color Harmonization (Table~\ref{tab:geometry_ablation}). Bottom: the model
        before Color Harmonization (\(\Theta^0\)) and results with D, DGH-Abs, and DGH
        (Table~\ref{tab:appearance_ablation}). All panels show the same scene and test
        view, highlighting local brightness and color transitions within the completed
        region, particularly along the boundary between light and dark tabletop areas.
    }
    \label{fig:ablation_vis}
\end{figure*}

\noindent\textbf{Geometric components.}
Table~\ref{tab:geometry_ablation} and Fig.~\ref{fig:ablation_vis} (top) evaluate each component removal after 3,000 geometric updates and 500 Color Harmonization updates with the full objective.
The Shape Inheritance ablation changes only the scale and rotation initialization, keeping donor matching and surface constraints; the other two variants disable surface constraints or the $\mathcal O/\mathcal B/\mathcal N$ update restrictions, and each resulting geometry defines its own surface graph.
Every removal degrades both metrics on both datasets under this shared protocol, with the largest drops differing by dataset.

On Inpaint360, removing Shape Inheritance causes the largest PSNR drop (4.5\%), indicating that compatible scale and rotation initialization remains beneficial even when surface constraints are retained.
On 360-USID, removing selective updates causes the largest drop (8.9\%), supporting controlled adaptation of retained Gaussians while new primitives are fitted.
Removing surface constraints costs 3.4\% and 4.8\%, supporting continued surface guidance after initialization.
The subsequent Color Harmonization adjusts colors without repositioning or reorienting Gaussians.
In the supplementary material, Color Harmonization improves every variant by 5.6\% to 11.4\% PSNR, yet no ablated variant catches up with the full model, and the results before Color Harmonization also rank the full model first.

In Fig.~\ref{fig:ablation_vis} (top), the differences are visible around the transition between the light and dark tabletop regions: the full configuration gives a more coherent color transition and local tone.
Shape Inheritance supplies scales and orientations compatible with the surrounding surface, reducing ambiguity in the initial Gaussian shapes.

\begin{table}[!t]
    \centering
    \caption{\textbf{Color Harmonization on independently prepared models.}
    GPGS-$J$ and GraftGS ($\Theta^0$) are obtained separately.
    None denotes no additional color refinement; D and DGH each use
    500 color updates with the objectives defined in
    Table~\ref{tab:appearance_ablation}.}
    \label{tab:matched_color_refinement}
    \footnotesize
    \setlength{\tabcolsep}{3pt}
    \renewcommand{\arraystretch}{1.05}
    \begin{tabular*}{\columnwidth}{@{\extracolsep{\fill}}llcccc@{}}
        \hline
        & & \multicolumn{2}{c}{Inpaint360}
        & \multicolumn{2}{c}{360-USID} \\
        \cline{3-4}\cline{5-6}
        \shortstack[l]{Model before\\color refinement} & Loss
        & PSNR $\uparrow$ & LPIPS $\downarrow$
        & PSNR $\uparrow$ & LPIPS $\downarrow$ \\
        \hline
        \rowcolor{refbg}
        GPGS-$J$ & None & 22.45 & 0.1638 & 17.92 & 0.2800 \\
        GPGS-$J$ & D & 23.58 & 0.1427 & 18.61 & 0.2564 \\
        GPGS-$J$ & DGH & 24.52 & 0.1392 & 19.68 & 0.2375 \\
        \hline
        \rowcolor{refbg}
        GraftGS ($\Theta^0$) & None & 22.53 & 0.1569 & 18.39 & 0.2785 \\
        GraftGS ($\Theta^0$) & D & 23.81 & 0.1451 & 19.08 & 0.2503 \\
        \rowcolor{oursbg}
        GraftGS ($\Theta^0$) & DGH
        & \textbf{24.86} & \textbf{0.1338}
        & \textbf{20.09} & \textbf{0.2279} \\
        \hline
    \end{tabular*}
\end{table}

Surface constraints discourage subsequent displacement and tilt during image fitting, while selective updates limit compensating changes to retained Gaussians as new ones adapt.
Initialization and surface constraints therefore act at different points in the geometric optimization process: the former supplies a compatible starting shape, while the latter limits how that shape departs from its local support.
Together with the table, these final renderings support the benefit of geometric processing even after color correction; Fig.~\ref{fig:teaser} separately visualizes surface alignment.

\flushbottom
\noindent\textbf{Color Harmonization.}
Optimized variants in Table~\ref{tab:appearance_ablation} and Fig.~\ref{fig:ablation_vis} (bottom) share $\Theta^0$, trainable DC coefficients, seed, camera schedule, and 500-update budget; geometry and retained parameters remain fixed.
All retain $\mathcal L_{\mathrm{amp}}$ with $\lambda_a=0.01$; only the D/G/H configuration and graph regularization target vary.
G alone is omitted: zero-initialized increments yield zero graph and amplitude gradients.
First, DGH improves PSNR over $\Theta^0$ by 10.3\% and 9.3\% and reduces LPIPS by 14.8\% and 18.2\%, despite updating only new-Gaussian DC colors.
Second, DGH performs best, exceeding D alone by 4.4\% and 5.3\% PSNR; on 360-USID, adding G to DH or H to DG lowers LPIPS from 0.2499 or 0.2404 to 0.2279; and removing photometric supervision (GH) costs 1.4\% and 2.3\% PSNR, consistent with high-pass matching providing no direct target for absolute brightness.
H and D reach 23.81 PSNR on Inpaint360 but remain below DGH, supporting complementary supervision.
Third, replacing increment coupling with absolute-color coupling (DGH-Abs) at the same graph weight lowers PSNR by 0.5\% and 1.0\% and raises LPIPS on both datasets.
This supports the second and third observations in Sec.~\ref{sec:intro}: neighboring corrections can be coordinated while existing color differences remain outside the graph's direct penalty.

In Fig.~\ref{fig:ablation_vis} (bottom), $\Theta^0$ and D show softer transitions between light and dark areas; DGH produces a sharper boundary and more coherent surrounding color.
D supplies absolute RGB targets, G coordinates corrections among compatible Gaussians, and H constrains local edges through reference high-pass residuals.
D-to-DGH panels show the joint effect of G and H; comparisons of DG and DH with DGH in Table~\ref{tab:appearance_ablation} isolate H and G, respectively.
DGH-Abs penalizes differences between final RGB-equivalent DC colors.
Increment regularization allows similar brightness corrections while retaining distinct colors, helping preserve the boundary.
This distinction matters at texture boundaries, where neighboring Gaussians can require a common brightness adjustment despite representing distinct texture colors.

\noindent\textbf{Applicability of Color Harmonization.}
\label{sec:matched_control}
To answer (iii), we test Color Harmonization on independently prepared models.
Table~\ref{tab:matched_color_refinement} compares GraftGS's $\Theta^0$ with independently reconstructed GPGS-$J$ using the same reference $J$, masks, and training/test split.
For each model, D and DGH independently optimize new-Gaussian DC coefficients for 500 updates.
On GPGS-$J$, DGH exceeds D by 4.0\% and 5.8\% PSNR on Inpaint360 and 360-USID, respectively, supporting applicability beyond GraftGS.
With matched DGH refinement, GraftGS achieves 1.4\% and 2.1\% higher PSNR and 3.9\% and 4.1\% lower LPIPS.
These gains under matched color-update budgets support complementary contributions from preparation and Color Harmonization.
With D alone, GPGS-$J$ achieves lower Inpaint360 LPIPS (0.1427 versus 0.1451), showing dependence on color objectives.
Since geometry and appearance differ between models, this comparison evaluates their combined contribution.

\section{Conclusion}
\label{sec:conclusion}

We presented GraftGS, which grafts new Gaussians into 3D scenes through Shape Inheritance and Color Harmonization.
Shape Inheritance transfers compatible background shapes, while Geometric Adaptation guides surface alignment through soft constraints and selective updates.
Color Harmonization coordinates additive color increments over a surface graph without directly smoothing texture colors.
Experiments on Inpaint360 and 360-USID demonstrate improved reconstruction quality and perceptual fidelity.

\noindent\textbf{Limitations.}
Shadows cast by the removed object may persist outside the edited region.
Jointly editing these shadows and the completed region remains future work.

\par
\raggedbottom
\FloatBarrier
\section*{LLM Usage Statement}
We used ChatGPT to assist with writing and revising this paper.
The authors take full responsibility for the research ideas, methods,
experiments, results, and conclusions.

{
    \small
    \bibliographystyle{ieeenat_fullname}
    \bibliography{main}

@article{kerbl2023gaussians,
  author  = {Kerbl, Bernhard and Kopanas, Georgios and Leimk{\"u}hler, Thomas and Drettakis, George},
  title   = {{3D Gaussian Splatting} for Real-Time Radiance Field Rendering},
  journal = {ACM Transactions on Graphics},
  volume  = {42},
  number  = {4},
  month   = jul,
  year    = {2023},
  url     = {https://repo-sam.inria.fr/fungraph/3d-gaussian-splatting/}
}

@inproceedings{huang2025dgic,
  author    = {Huang, Sheng-Yu and Chou, Zi-Ting and Wang, Yu-Chiang Frank},
  title     = {{3D Gaussian Inpainting} with Depth-Guided Cross-View Consistency},
  booktitle = {Proceedings of the IEEE/CVF Conference on Computer Vision and Pattern Recognition (CVPR)},
  month     = jun,
  year      = {2025},
  pages     = {26704--26713},
  url       = {https://openaccess.thecvf.com/content/CVPR2025/html/Huang_3D_Gaussian_Inpainting_with_Depth-Guided_Cross-View_Consistency_CVPR_2025_paper.html}
}

@inproceedings{pan2025diga3d,
  author    = {Pan, Jingyi and Xu, Dan and Luo, Qiong},
  title     = {{DiGA3D}: Coarse-to-Fine Diffusional Propagation of Geometry and Appearance for Versatile {3D} Inpainting},
  booktitle = {Proceedings of the IEEE/CVF International Conference on Computer Vision (ICCV)},
  month     = oct,
  year      = {2025},
  pages     = {16345--16355},
  url       = {https://openaccess.thecvf.com/content/ICCV2025/html/Pan_DiGA3D_Coarse-to-Fine_Diffusional_Propagation_of_Geometry_and_Appearance_for_Versatile_ICCV_2025_paper.html}
}

@inproceedings{cheng2025painpainter,
  author    = {Cheng, Yuxin and Huang, Binxiao and Wu, Taiqiang and Zhou, Wenyong and Ding, Chenchen and Liu, Zhengwu and Chesi, Graziano and Wong, Ngai},
  title     = {Perspective-aware {3D Gaussian Inpainting} with Multi-view Consistency},
  booktitle = {Proceedings of the IEEE/CVF International Conference on Computer Vision (ICCV)},
  month     = oct,
  year      = {2025},
  pages     = {28503--28513},
  url       = {https://openaccess.thecvf.com/content/ICCV2025/html/Cheng_Perspective-aware_3D_Gaussian_Inpainting_with_Multi-view_Consistency_ICCV_2025_paper.html}
}

@article{lee2026gpgs,
  author  = {Lee, Yongjoon and Cho, Donghyeon},
  title   = {{GPGS}: Consistent {3D} Object Removal via Geometry-Aware {3D} Inpainting and Projected Image Refinement in {3D Gaussian Splatting}},
  journal = {Proceedings of the AAAI Conference on Artificial Intelligence},
  volume  = {40},
  number  = {8},
  pages   = {5927--5935},
  year    = {2026},
  doi     = {10.1609/aaai.v40i8.37515},
  url     = {https://ojs.aaai.org/index.php/AAAI/article/view/37515}
}

@inproceedings{zhao2026goris,
  author    = {Zhao, Yonghao and Gao, Yupeng and Yang, Jian and Xie, Jin and Wang, Beibei},
  title     = {{GOR-IS}: {3D Gaussian} Object Removal In the Intrinsic Space},
  booktitle = {Proceedings of the IEEE/CVF Conference on Computer Vision and Pattern Recognition (CVPR)},
  month     = jun,
  year      = {2026},
  pages     = {40896--40906},
  url       = {https://openaccess.thecvf.com/content/CVPR2026/html/Zhao_GOR-IS_3D_Gaussian_Object_Removal_In_the_Intrinsic_Space_CVPR_2026_paper.html}
}

@inproceedings{zhang2024fregs,
  author    = {Zhang, Jiahui and Zhan, Fangneng and Xu, Muyu and Lu, Shijian and Xing, Eric},
  title     = {{FreGS}: {3D Gaussian Splatting} with Progressive Frequency Regularization},
  booktitle = {Proceedings of the IEEE/CVF Conference on Computer Vision and Pattern Recognition (CVPR)},
  month     = jun,
  year      = {2024},
  pages     = {21424--21433},
  url       = {https://openaccess.thecvf.com/content/CVPR2024/html/Zhang_FreGS_3D_Gaussian_Splatting_with_Progressive_Frequency_Regularization_CVPR_2024_paper.html}
}

@article{shuman2013graphsignals,
  author        = {Shuman, David I. and Narang, Sunil K. and Frossard, Pascal and Ortega, Antonio and Vandergheynst, Pierre},
  title         = {The Emerging Field of Signal Processing on Graphs: Extending High-Dimensional Data Analysis to Networks and Other Irregular Domains},
  year          = {2013},
  journal       = {IEEE Signal Processing Magazine},
  volume        = {30},
  number        = {3},
  pages         = {83--98},
  doi           = {10.1109/MSP.2012.2235192},
  eprint        = {1211.0053},
  archivePrefix = {arXiv},
  url           = {https://arxiv.org/abs/1211.0053}
}

@misc{guang2026texmor,
  author        = {Guang, Kunxin and Zhao, Yonghao and Yang, Jian and Wang, Beibei},
  title         = {{3DTexMOR}: {3D Gaussian} Multi-Object Removal via Texture-Space Inpainting},
  year          = {2026},
  eprint        = {2610.11198},
  note          = {arXiv preprint arXiv:2610.11198},
  archivePrefix = {arXiv},
  primaryClass  = {cs.CV},
  url           = {https://arxiv.org/abs/2610.11198}
}

@inproceedings{mirzaei2023spinnerf,
  author    = {Mirzaei, Ashkan and Aumentado-Armstrong, Tristan and Derpanis, Konstantinos G. and Kelly, Jonathan and Brubaker, Marcus A. and Gilitschenski, Igor and Levinshtein, Alex},
  title     = {{SPIn-NeRF}: Multiview Segmentation and Perceptual Inpainting With Neural Radiance Fields},
  booktitle = {Proceedings of the IEEE/CVF Conference on Computer Vision and Pattern Recognition (CVPR)},
  year      = {2023},
  pages     = {20669--20679},
  url       = {https://openaccess.thecvf.com/content/CVPR2023/html/Mirzaei_SPIn-NeRF_Multiview_Segmentation_and_Perceptual_Inpainting_With_Neural_Radiance_Fields_CVPR_2023_paper.html}
}

@inproceedings{weber2024nerfiller,
  author    = {Weber, Ethan and Holynski, Aleksander and Jampani, Varun and Saxena, Saurabh and Snavely, Noah and Kar, Abhishek and Kanazawa, Angjoo},
  title     = {{NeRFiller}: Completing Scenes via Generative {3D} Inpainting},
  booktitle = {Proceedings of the IEEE/CVF Conference on Computer Vision and Pattern Recognition (CVPR)},
  year      = {2024},
  pages     = {20731--20741},
  url       = {https://openaccess.thecvf.com/content/CVPR2024/html/Weber_NeRFiller_Completing_Scenes_via_Generative_3D_Inpainting_CVPR_2024_paper.html}
}

@inproceedings{chen2024mvipnerf,
  author    = {Chen, Honghua and Loy, Chen Change and Pan, Xingang},
  title     = {{MVIP-NeRF}: Multi-view {3D} Inpainting on {NeRF} Scenes via Diffusion Prior},
  booktitle = {Proceedings of the IEEE/CVF Conference on Computer Vision and Pattern Recognition (CVPR)},
  year      = {2024},
  pages     = {5344--5353},
  url       = {https://openaccess.thecvf.com/content/CVPR2024/html/Chen_MVIP-NeRF_Multi-view_3D_Inpainting_on_NeRF_Scenes_via_Diffusion_Prior_CVPR_2024_paper.html}
}

@inproceedings{ye2024gaussiangrouping,
  author    = {Ye, Mingqiao and Danelljan, Martin and Yu, Fisher and Ke, Lei},
  title     = {{Gaussian Grouping}: Segment and Edit Anything in {3D} Scenes},
  booktitle = {Proceedings of the European Conference on Computer Vision (ECCV)},
  year      = {2024},
  url       = {https://www.ecva.net/papers/eccv_2024/papers_ECCV/html/4195_ECCV_2024_paper.php}
}

@misc{liu2024infusion,
  author        = {Liu, Zhiheng and Ouyang, Hao and Wang, Qiuyu and Cheng, Ka Leong and Xiao, Jie and Zhu, Kai and Xue, Nan and Liu, Yu and Shen, Yujun and Cao, Yang},
  title         = {{InFusion}: Inpainting {3D Gaussians} via Learning Depth Completion from Diffusion Prior},
  year          = {2024},
  eprint        = {2404.11613},
  note          = {arXiv preprint arXiv:2404.11613},
  archivePrefix = {arXiv},
  primaryClass  = {cs.CV},
  url           = {https://arxiv.org/abs/2404.11613}
}

@inproceedings{mirzaei2023reference,
  author    = {Mirzaei, Ashkan and Aumentado-Armstrong, Tristan and Brubaker, Marcus A. and Kelly, Jonathan and Levinshtein, Alex and Derpanis, Konstantinos G. and Gilitschenski, Igor},
  title     = {Reference-guided Controllable Inpainting of Neural Radiance Fields},
  booktitle = {Proceedings of the IEEE/CVF International Conference on Computer Vision (ICCV)},
  year      = {2023},
  pages     = {17815--17825},
  url       = {https://openaccess.thecvf.com/content/ICCV2023/html/Mirzaei_Reference-guided_Controllable_Inpainting_of_Neural_Radiance_Fields_ICCV_2023_paper.html}
}

@misc{mirzaei2024reffusion,
  author        = {Mirzaei, Ashkan and De Lutio, Riccardo and Kim, Seung Wook and Acuna, David and Kelly, Jonathan and Fidler, Sanja and Gilitschenski, Igor and Gojcic, Zan},
  title         = {{RefFusion}: Reference Adapted Diffusion Models for {3D} Scene Inpainting},
  year          = {2024},
  eprint        = {2404.10765},
  note          = {arXiv preprint arXiv:2404.10765},
  archivePrefix = {arXiv},
  primaryClass  = {cs.CV},
  url           = {https://arxiv.org/abs/2404.10765}
}

@inproceedings{wu2025aurafusion360,
  author    = {Wu, Chung-Ho and Chen, Yang-Jung and Chen, Ying-Huan and Lee, Jie-Ying and Ke, Bo-Hsu and Mu, Chun-Wei Tuan and Huang, Yi-Chuan and Lin, Chin-Yang and Chen, Min-Hung and Lin, Yen-Yu and Liu, Yu-Lun},
  title     = {{AuraFusion360}: Augmented Unseen Region Alignment for Reference-based 360{\textdegree} Unbounded Scene Inpainting},
  booktitle = {Proceedings of the IEEE/CVF Conference on Computer Vision and Pattern Recognition (CVPR)},
  year      = {2025},
  pages     = {16366--16376},
  url       = {https://kkennethwu.github.io/aurafusion360/}
}

@article{seo2026repaintgs,
  author  = {Seo, Ji Hyun and Yoo, Byounhyun and Kim, Gerard Jounghyun},
  title   = {Reference-guided Gaussian splatting for realistic and view-consistent {3D} scene inpainting},
  journal = {Computational Visual Media},
  year    = {2026},
  doi     = {10.26599/CVM.2025.9450524},
  note    = {Early access},
  url     = {https://ieeexplore.ieee.org/abstract/document/11677372/}
}

@inproceedings{wang2024gscream,
  author    = {Wang, Yuxin and Wu, Qianyi and Zhang, Guofeng and Xu, Dan},
  title     = {Learning {3D} Geometry and Feature Consistent Gaussian Splatting for Object Removal},
  booktitle = {Proceedings of the European Conference on Computer Vision (ECCV)},
  year      = {2024},
  url       = {https://www.ecva.net/papers/eccv_2024/papers_ECCV/html/294_ECCV_2024_paper.php}
}

@article{perez2003poisson,
  author  = {P{\'e}rez, Patrick and Gangnet, Michel and Blake, Andrew},
  title   = {Poisson Image Editing},
  journal = {ACM Transactions on Graphics},
  volume  = {22},
  number  = {3},
  pages   = {313--318},
  year    = {2003},
  doi     = {10.1145/882262.882269},
  url     = {https://www.cs.jhu.edu/~misha/Fall07/Papers/Perez03.pdf}
}

@inproceedings{lempitsky2007seamless,
  author    = {Lempitsky, Victor and Ivanov, Denis},
  title     = {Seamless Mosaicing of Image-Based Texture Maps},
  booktitle = {Proceedings of the IEEE Conference on Computer Vision and Pattern Recognition (CVPR)},
  year      = {2007},
  pages     = {1--6},
  doi       = {10.1109/CVPR.2007.383078},
  url       = {https://www.robots.ox.ac.uk/~vilem/SeamlessMosaicing.pdf}
}

@inproceedings{waechter2014color,
  author    = {Waechter, Michael and Moehrle, Nils and Goesele, Michael},
  title     = {Let There Be Color! Large-Scale Texturing of {3D} Reconstructions},
  booktitle = {Proceedings of the European Conference on Computer Vision (ECCV)},
  year      = {2014},
  doi       = {10.1007/978-3-319-10602-1_54},
  url       = {https://download.hrz.tu-darmstadt.de/pub/FB20/GCC/paper/Waechter-2014-LTB.pdf}
}

@article{wang2024bilateral,
  author  = {Wang, Yuehao and Wang, Chaoyi and Gong, Bingchen and Xue, Tianfan},
  title   = {Bilateral Guided Radiance Field Processing},
  journal = {ACM Transactions on Graphics},
  volume  = {43},
  number  = {4},
  pages   = {1--13},
  year    = {2024},
  url     = {https://bilarfpro.github.io/}
}

@inproceedings{ni2024fdl,
  author    = {Ni, Zhangkai and Wu, Juncheng and Wang, Zian and Yang, Wenhan and Wang, Hanli and Ma, Lin},
  title     = {Misalignment-Robust Frequency Distribution Loss for Image Transformation},
  booktitle = {Proceedings of the IEEE/CVF Conference on Computer Vision and Pattern Recognition (CVPR)},
  year      = {2024},
  pages     = {2910--2919},
  url       = {https://openaccess.thecvf.com/content/CVPR2024/html/Ni_Misalignment-Robust_Frequency_Distribution_Loss_for_Image_Transformation_CVPR_2024_paper.html}
}

@inproceedings{wang2026inpaint360gs,
  author    = {Wang, Shaoxiang and Zhang, Shihong and Millerdurai, Christen and Westermann, R{\"u}diger and Stricker, Didier and Pagani, Alain},
  title     = {{Inpaint360GS}: Efficient Object-Aware {3D} Inpainting via Gaussian Splatting for 360{\textdegree} Scenes},
  booktitle = {Proceedings of the IEEE/CVF Winter Conference on Applications of Computer Vision (WACV)},
  month     = mar,
  year      = {2026},
  pages     = {117--127},
  doi       = {10.1109/WACV61042.2026.00020},
  url       = {https://openaccess.thecvf.com/content/WACV2026/html/Wang_Inpaint360GS_Efficient_Object-Aware_3D_Inpainting_via_Gaussian_Splatting_for_360deg_WACV_2026_paper.html}
}

@inproceedings{kim2026coin,
  author    = {Kim, Hana and Kim, Minje and Kim, Tae-Kyun},
  title     = {{CoIn}: Comprehensive {2D-3D} Inpainting with Gaussian Splatting Guidance},
  booktitle = {Proceedings of the European Conference on Computer Vision (ECCV)},
  year      = {2026},
  url       = {https://arxiv.org/abs/2606.27584}
}

@article{wang2004ssim,
  author  = {Wang, Zhou and Bovik, Alan C. and Sheikh, Hamid R. and Simoncelli, Eero P.},
  title   = {Image Quality Assessment: From Error Visibility to Structural Similarity},
  journal = {IEEE Transactions on Image Processing},
  volume  = {13},
  number  = {4},
  pages   = {600--612},
  year    = {2004},
  url     = {https://eceweb.uwaterloo.ca/~z70wang/publications/ssim.html}
}

@inproceedings{zhang2018lpips,
  author    = {Zhang, Richard and Isola, Phillip and Efros, Alexei A. and Shechtman, Eli and Wang, Oliver},
  title     = {The Unreasonable Effectiveness of Deep Features as a Perceptual Metric},
  booktitle = {Proceedings of the IEEE Conference on Computer Vision and Pattern Recognition (CVPR)},
  year      = {2018},
  pages     = {586--595},
  url       = {https://openaccess.thecvf.com/content_cvpr_2018/html/Zhang_The_Unreasonable_Effectiveness_CVPR_2018_paper.html}
}

@inproceedings{mildenhall2020nerf,
  author    = {Mildenhall, Ben and Srinivasan, Pratul P. and Tancik, Matthew and Barron, Jonathan T. and Ramamoorthi, Ravi and Ng, Ren},
  title     = {{NeRF}: Representing Scenes as Neural Radiance Fields for View Synthesis},
  booktitle = {Proceedings of the European Conference on Computer Vision (ECCV)},
  year      = {2020},
  url       = {https://www.matthewtancik.com/nerf}
}

@inproceedings{guedon2024sugar,
  author    = {Gu{\'e}don, Antoine and Lepetit, Vincent},
  title     = {{SuGaR}: Surface-Aligned Gaussian Splatting for Efficient {3D} Mesh Reconstruction and High-Quality Mesh Rendering},
  booktitle = {Proceedings of the IEEE/CVF Conference on Computer Vision and Pattern Recognition (CVPR)},
  year      = {2024},
  url       = {https://anttwo.github.io/sugar/}
}

@inproceedings{huang2024twodgs,
  author    = {Huang, Binbin and Yu, Zehao and Chen, Anpei and Geiger, Andreas and Gao, Shenghua},
  title     = {{2D Gaussian Splatting} for Geometrically Accurate Radiance Fields},
  booktitle = {ACM SIGGRAPH 2024 Conference Papers},
  year      = {2024},
  pages     = {1--11},
  doi       = {10.1145/3641519.3657428},
  url       = {https://surfsplatting.github.io/}
}

@article{chen2025pgsr,
  author  = {Chen, Danpeng and Li, Hai and Ye, Weicai and Wang, Yifan and Xie, Weijian and Zhai, Shangjin and Wang, Nan and Liu, Haomin and Bao, Hujun and Zhang, Guofeng},
  title   = {{PGSR}: Planar-Based Gaussian Splatting for Efficient and High-Fidelity Surface Reconstruction},
  journal = {IEEE Transactions on Visualization and Computer Graphics},
  volume  = {31},
  number  = {9},
  pages   = {6100--6111},
  year    = {2025},
  doi     = {10.1109/TVCG.2024.3494046},
  url     = {https://arxiv.org/abs/2406.06521}
}

@inproceedings{gong2023seamlessnerf,
  author    = {Gong, Bingchen and Wang, Yuehao and Han, Xiaoguang and Dou, Qi},
  title     = {{SeamlessNeRF}: Stitching Part {NeRFs} with Gradient Propagation},
  booktitle = {SIGGRAPH Asia 2023 Conference Papers},
  year      = {2023},
  pages     = {1--10},
  doi       = {10.1145/3610548.3618238},
  url       = {https://arxiv.org/abs/2311.16127}
}

@inproceedings{zhu2003harmonic,
  author    = {Zhu, Xiaojin and Ghahramani, Zoubin and Lafferty, John},
  title     = {Semi-Supervised Learning Using Gaussian Fields and Harmonic Functions},
  booktitle = {Proceedings of the Twentieth International Conference on Machine Learning (ICML)},
  year      = {2003},
  url       = {https://pages.cs.wisc.edu/~jerryzhu/ssl/pub/zgl.pdf}
}

@misc{lallouet2026wings,
  author        = {Lallouet, No{\'e} and Fischer, Michael and Michel, Elie},
  title         = {{WINGS}: Reference-Free Gaussian Splatting Inpainting with {3D}-Native Generative Priors},
  year          = {2026},
  eprint        = {2609.37816},
  archivePrefix = {arXiv},
  primaryClass  = {cs.CV},
  note          = {arXiv preprint arXiv:2609.37816},
  url           = {https://arxiv.org/abs/2609.37816}
}

@inproceedings{gao2025gaussianstitching,
  author    = {Gao, Xinyu and Yang, Ziyi and Gong, Bingchen and Han, Xiaoguang and Yang, Sipeng and Jin, Xiaogang},
  title     = {Towards Realistic Example-based Modeling via {3D Gaussian Stitching}},
  booktitle = {Proceedings of the IEEE/CVF Conference on Computer Vision and Pattern Recognition (CVPR)},
  month     = jun,
  year      = {2025},
  pages     = {26597--26607},
  url       = {https://openaccess.thecvf.com/content/CVPR2025/html/Gao_Towards_Realistic_Example-based_Modeling_via_3D_Gaussian_Stitching_CVPR_2025_paper.html}
}

@inproceedings{suvorov2022lama,
  author    = {Suvorov, Roman and Logacheva, Elizaveta and Mashikhin, Anton and Remizova, Anastasia and Ashukha, Arsenii and Silvestrov, Aleksei and Kong, Naejin and Goka, Harshith and Park, Kiwoong and Lempitsky, Victor},
  title     = {Resolution-Robust Large Mask Inpainting With Fourier Convolutions},
  booktitle = {Proceedings of the IEEE/CVF Winter Conference on Applications of Computer Vision (WACV)},
  year      = {2022},
  pages     = {2149--2159},
  url       = {https://openaccess.thecvf.com/content/WACV2022/html/Suvorov_Resolution-Robust_Large_Mask_Inpainting_With_Fourier_Convolutions_WACV_2022_paper.html}
}

@inproceedings{rombach2022ldm,
  author    = {Rombach, Robin and Blattmann, Andreas and Lorenz, Dominik and Esser, Patrick and Ommer, Bj{\"o}rn},
  title     = {High-Resolution Image Synthesis With Latent Diffusion Models},
  booktitle = {Proceedings of the IEEE/CVF Conference on Computer Vision and Pattern Recognition (CVPR)},
  year      = {2022},
  pages     = {10684--10695},
  url       = {https://openaccess.thecvf.com/content/CVPR2022/papers/Rombach_High-Resolution_Image_Synthesis_With_Latent_Diffusion_Models_CVPR_2022_paper.pdf}
}

@inproceedings{lugmayr2022repaint,
  author    = {Lugmayr, Andreas and Danelljan, Martin and Romero, Andres and Yu, Fisher and Timofte, Radu and Van Gool, Luc},
  title     = {{RePaint}: Inpainting Using Denoising Diffusion Probabilistic Models},
  booktitle = {Proceedings of the IEEE/CVF Conference on Computer Vision and Pattern Recognition (CVPR)},
  year      = {2022},
  url       = {https://openaccess.thecvf.com/content/CVPR2022/papers/Lugmayr_RePaint_Inpainting_Using_Denoising_Diffusion_Probabilistic_Models_CVPR_2022_paper.pdf}
}

@inproceedings{meng2022sdedit,
  author    = {Meng, Chenlin and He, Yutong and Song, Yang and Song, Jiaming and Wu, Jiajun and Zhu, Jun-Yan and Ermon, Stefano},
  title     = {{SDEdit}: Guided Image Synthesis and Editing with Stochastic Differential Equations},
  booktitle = {International Conference on Learning Representations (ICLR)},
  year      = {2022},
  url       = {https://sde-image-editing.github.io/}
}

@inproceedings{wang2024innerf360,
  author    = {Wang, Dongqing and Zhang, Tong and Abboud, Alaa and S{\"u}sstrunk, Sabine},
  title     = {{InNeRF360}: Text-Guided {3D}-Consistent Object Inpainting on 360-degree Neural Radiance Fields},
  booktitle = {Proceedings of the IEEE/CVF Conference on Computer Vision and Pattern Recognition (CVPR)},
  year      = {2024},
  url       = {https://ivrl.github.io/InNeRF360/}
}

@inproceedings{pang2022pointmae,
  author    = {Pang, Yatian and Wang, Wenxiao and Tay, Francis E. H. and Liu, Wei and Tian, Yonghong and Yuan, Li},
  title     = {Masked Autoencoders for Point Cloud Self-supervised Learning},
  booktitle = {Proceedings of the European Conference on Computer Vision (ECCV)},
  year      = {2022},
  url       = {https://www.ecva.net/papers/eccv_2022/papers_ECCV/papers/136620591.pdf}
}

@inproceedings{dai2024surfels,
  author    = {Dai, Pinxuan and Xu, Jiamin and Xie, Wenxiang and Liu, Xinguo and Wang, Huamin and Xu, Weiwei},
  title     = {High-quality Surface Reconstruction using Gaussian Surfels},
  booktitle = {ACM SIGGRAPH 2024 Conference Papers},
  year      = {2024},
  pages     = {1--11},
  doi       = {10.1145/3641519.3657441},
  url       = {https://wanghmin.github.io/publication/dai-2024-hqs/Dai-2024-HQS.pdf}
}

@article{yu2024gof,
  author  = {Yu, Zehao and Sattler, Torsten and Geiger, Andreas},
  title   = {Gaussian Opacity Fields: Efficient Adaptive Surface Reconstruction in Unbounded Scenes},
  journal = {ACM Transactions on Graphics},
  year    = {2024},
  url     = {https://niujinshuchong.github.io/gaussian-opacity-fields/}
}

@inproceedings{lu2024scaffoldgs,
  author    = {Lu, Tao and Yu, Mulin and Xu, Linning and Xiangli, Yuanbo and Wang, Limin and Lin, Dahua and Dai, Bo},
  title     = {{Scaffold-GS}: Structured {3D} Gaussians for View-Adaptive Rendering},
  booktitle = {Proceedings of the IEEE/CVF Conference on Computer Vision and Pattern Recognition (CVPR)},
  year      = {2024},
  pages     = {20654--20664},
  url       = {https://city-super.github.io/scaffold-gs/}
}

@inproceedings{haque2023instructnerf,
  author    = {Haque, Ayaan and Tancik, Matthew and Efros, Alexei A. and Holynski, Aleksander and Kanazawa, Angjoo},
  title     = {{Instruct-NeRF2NeRF}: Editing {3D} Scenes with Instructions},
  booktitle = {Proceedings of the IEEE/CVF International Conference on Computer Vision (ICCV)},
  year      = {2023},
  url       = {https://instruct-nerf2nerf.github.io/}
}

@inproceedings{wu2024gaussctrl,
  author    = {Wu, Jing and Bian, Jia-Wang and Li, Xinghui and Wang, Guangrun and Reid, Ian and Torr, Philip and Prisacariu, Victor Adrian},
  title     = {{GaussCtrl}: Multi-View Consistent Text-Driven {3D Gaussian Splatting} Editing},
  booktitle = {Proceedings of the European Conference on Computer Vision (ECCV)},
  year      = {2024},
  url       = {https://gaussctrl.active.vision/}
}

@article{burt1983spline,
  author  = {Burt, Peter J. and Adelson, Edward H.},
  title   = {A Multiresolution Spline With Application to Image Mosaics},
  journal = {ACM Transactions on Graphics},
  volume  = {2},
  number  = {4},
  pages   = {217--236},
  year    = {1983},
  url     = {https://persci.mit.edu/pub_pdfs/spline83.pdf}
}

@inproceedings{martinbrualla2021nerfw,
  author    = {Martin-Brualla, Ricardo and Radwan, Noha and Sajjadi, Mehdi S. M. and Barron, Jonathan T. and Dosovitskiy, Alexey and Duckworth, Daniel},
  title     = {{NeRF} in the Wild: Neural Radiance Fields for Unconstrained Photo Collections},
  booktitle = {Proceedings of the IEEE/CVF Conference on Computer Vision and Pattern Recognition (CVPR)},
  year      = {2021},
  url       = {https://openaccess.thecvf.com/content/CVPR2021/papers/Martin-Brualla_NeRF_in_the_Wild_Neural_Radiance_Fields_for_Unconstrained_Photo_CVPR_2021_paper.pdf}
}

@article{levin2004colorization,
  author  = {Levin, Anat and Lischinski, Dani and Weiss, Yair},
  title   = {Colorization using Optimization},
  journal = {ACM Transactions on Graphics},
  volume  = {23},
  number  = {3},
  pages   = {689--694},
  year    = {2004},
  doi     = {10.1145/1015706.1015780},
  url     = {https://homepages.inf.ed.ac.uk/ksubr/Files/Papers/p689-levin.pdf}
}

@inproceedings{jiang2021ffl,
  author    = {Jiang, Liming and Dai, Bo and Wu, Wayne and Loy, Chen Change},
  title     = {Focal Frequency Loss for Image Reconstruction and Synthesis},
  booktitle = {Proceedings of the IEEE/CVF International Conference on Computer Vision (ICCV)},
  year      = {2021},
  pages     = {13919--13929},
  url       = {https://openaccess.thecvf.com/content/ICCV2021/html/Jiang_Focal_Frequency_Loss_for_Image_Reconstruction_and_Synthesis_ICCV_2021_paper.html}
}

@inproceedings{chen2025gsroadpatching,
  author    = {Chen, Guo and Liu, Jiarun and Du, Sicong and
               Wu, Chenming and Li, Deqi and Huang, Shi-Sheng and
               Zhang, Guofeng and Yang, Sheng},
  title     = {{GS-RoadPatching}: Inpainting Gaussians via
               {3D} Searching and Placing for Driving Scenes},
  booktitle = {SIGGRAPH Asia 2025 Conference Papers},
  year      = {2025},
  doi       = {10.1145/3757377.3763892}
}

@inproceedings{yu2024mipsplatting,
  author    = {Yu, Zehao and Chen, Anpei and Huang, Binbin and Sattler, Torsten and Geiger, Andreas},
  title     = {{Mip-Splatting}: Alias-free {3D Gaussian Splatting}},
  booktitle = {Proceedings of the IEEE/CVF Conference on Computer Vision and Pattern Recognition (CVPR)},
  year      = {2024},
  url       = {https://niujinshuchong.github.io/mip-splatting/}
}

@inproceedings{carion2026sam3,
  author    = {Carion, Nicolas and Gustafson, Laura and Hu, Yuan-Ting and Debnath, Shoubhik and Hu, Ronghang and Suris Coll-Vinent, Didac and Ryali, Chaitanya and Alwala, Kalyan Vasudev and Khedr, Haitham and Huang, Andrew and others},
  title     = {{SAM 3}: Segment Anything with Concepts},
  booktitle = {International Conference on Learning Representations (ICLR)},
  year      = {2026},
  pages     = {138846--138923}
}
}

\clearpage
\setcounter{dbltopnumber}{3}
\maketitlesupplementary
\appendix
\setcounter{table}{0}
\setcounter{figure}{0}
\setcounter{equation}{0}
\renewcommand{\thetable}{S\arabic{table}}
\renewcommand{\thefigure}{S\arabic{figure}}
\renewcommand{\theequation}{S\arabic{equation}}
\ifdefined\theHtable\renewcommand{\theHtable}{supp.\arabic{table}}\fi
\ifdefined\theHfigure\renewcommand{\theHfigure}{supp.\arabic{figure}}\fi
\ifdefined\theHequation\renewcommand{\theHequation}{supp.\arabic{equation}}\fi

This supplement expands the evaluation protocol, implementation details, and analyses reported in the main paper. The numerical tables use the same reported results, dataset scope, and display precision. Additional qualitative comparisons cover all eleven Inpaint360 scenes and all seven 360-USID scenes, together with six viewpoints per selected Inpaint360 scene and matched RGB/depth examples from both datasets.

\section{Evaluation and Implementation Details}
\label{sec:supp_experimental_details}
This section collects the evaluation and optimization settings accompanying Secs.~\ref*{sec:method} and~\ref*{sec:experiments} of the main paper.

\subsection{Inputs and Evaluation}
\label{sec:supp_input_protocol}
GraftGS takes posed training images, object masks, a reconstructed Gaussian scene, and a separately supplied object-free reference $J$ with its camera. Inpaint360 has 11 scenes and 414 test views, evaluated at half resolution; its first object-free ground-truth view supplies $J$ and is excluded from evaluation. 360-USID has seven scenes and 230 test views, evaluated at the provided resolution, with a separate reference.

\paragraph{Metrics and aggregation.}
The metrics are full-image PSNR, SSIM, and LPIPS-Alex. Methods share evaluation viewpoints and resolutions; variants within each ablation also share bilinearly resized ground truth. For metric $m_{s,v}$ on view $v$ of scene $s$,
\begin{equation}
 \overline m=\frac{1}{|\mathcal S|}\sum_{s\in\mathcal S}
 \left(\frac{1}{|\mathcal V_s|}\sum_{v\in\mathcal V_s}m_{s,v}\right),
 \label{eq:supp_aggregation}
\end{equation}
where $\mathcal V_s$ is the evaluated view set and $\mathcal S$ the scene set of one dataset. Scenes receive equal weight despite different view counts. Training masks define supervision supports rather than the evaluation region. Training weighted SSIM and evaluation SSIM have separate roles.

\paragraph{Comparison inputs.}
Main-table baselines use their official implementations and their respective auxiliary-input pipelines. Geometric ablations share the preparation output and remove the specified component. Color ablations share $\Theta^0$, graph, trainable DC coefficients, seed, camera schedule, and 500-update budget. The matched-reference control supplies independently prepared GPGS-$J$ and GraftGS models with the same $J$, masks, and training/test split; each model defines its own graph.

\subsection{Preparation and Geometric Optimization}
\label{sec:supp_geometric_implementation}
\begin{figure*}[!t]
 \centering
 \includegraphics[width=.9\textwidth]{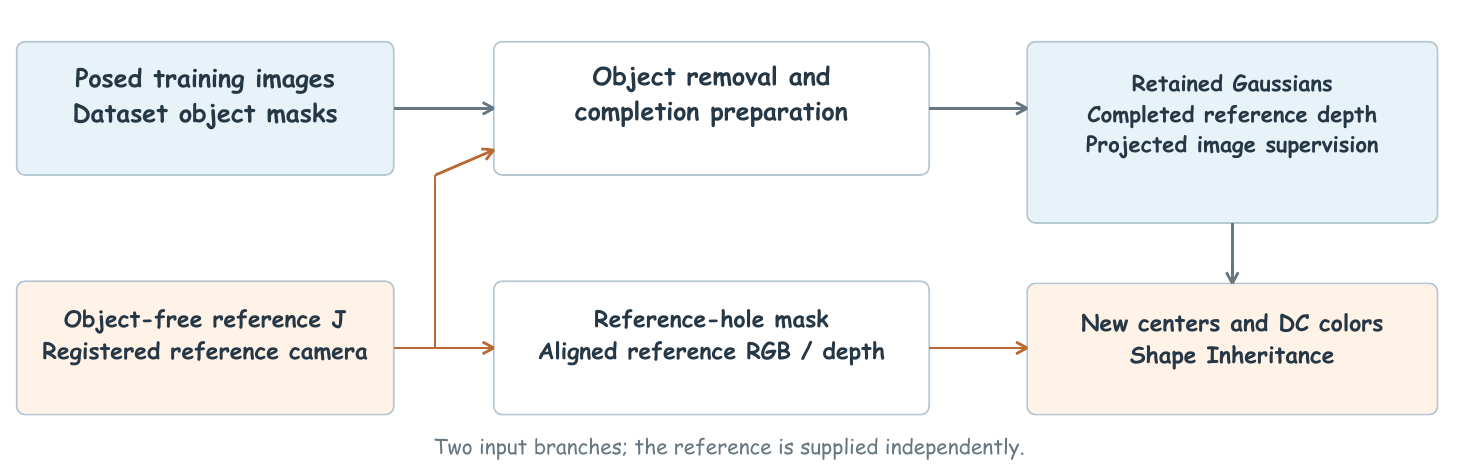}
 \caption{\textbf{Inputs and preparation dependencies.} Training observations and the independently supplied reference form two input branches. Preparation supplies retained Gaussians, completed depth, and projected supervision. The undilated reference-hole mask selects new centers; the reference supplies their initial DC colors.}
 \label{fig:supp_preparation}
\end{figure*}

\paragraph{Input and mask roles.}
Figure~\ref{fig:supp_preparation} distinguishes training observations from the separately supplied reference. Preparation provides retained Gaussians, completed reference depth, and projected-image supervision. Dataset masks identify removed objects; SAM~3 produces the reference-hole mask. Masks use nearest-neighbor resizing when needed, thresholding at gray values $>127$, and remain fixed during optimization. New centers use the undilated reference hole, while a dilated copy serves projection preparation. The $5\times5$ background-exclusion dilation used during color supervision is a separate operation.

\paragraph{Shape and support.}
Local depth neighborhoods provide normals, rejecting degeneracy and sharp depth changes. Each valid new center queries eight nearest retained Gaussians and selects the nearest candidate passing Eq.~\textup{(\ref*{eq:surface_compatibility})}. It inherits scale and rotation, keeps its back-projected center, initializes DC from $\operatorname{RGB2SH}(J)$, and initializes higher-order SH to $0.25$ times the donor's coefficients. Unmatched new Gaussians skip shape transfer and receive no support plane. New Gaussians use donor-centered support planes; compatible retained Gaussians use their own initial centers and normal proxies. Planes remain fixed during geometric fitting.

\paragraph{Updates and objective.}
New, compatible retained, and other retained Gaussians form $\mathcal N$, $\mathcal B$, and $\mathcal O$. Selective updates scale the optimizer-proposed parameter displacement by $1$, $0.1$, and $0$, respectively. Protected $\mathcal O$ Gaussians are excluded from cloning, splitting, and pruning; topology changes preserve group identities and local support.
Geometric Adaptation uses $\mathcal L_{\mathrm{photo}}+\mathcal L_{\mathrm{surf}}$ for 3,000 updates, activating surface constraints after the first 500. The image term is $0.8\mathcal L_1^w+0.2\mathcal L_{1-\mathrm{SSIM}}^w$ with fully valid $11\times11$ SSIM windows and no division by two. Surface weights are $0.1$ for normal displacement and $0.005$ for normal alignment; empty support contributes zero. The final geometric checkpoint is $\Theta^0$.

\subsection{Graph and Color Optimization}
\label{sec:supp_color_implementation}
\paragraph{Fixed graph and parameters.}
The graph connects reliably supported new Gaussians and nearby retained Gaussians projecting to valid reference-background pixels. It uses up to 16 neighbors per node and bidirectional surface compatibility at $\Theta^0$. The farthest queried distance defines $h_i\geq10^{-6}$; edges satisfy $\|\mu_i-\mu_j\|\leq3\min(h_i,h_j)$ and have the fixed weights defined in Sec.~\ref*{sec:appearance_refinement}. Each undirected edge involves a new Gaussian. Only new-Gaussian DC increments are optimized; all geometry, opacity, higher-order SH, topology, and retained parameters remain fixed. Retained nodes have zero increments. New Gaussians without edges still receive the enabled data terms and amplitude penalty.

\paragraph{Supervision and optimization.}
D uses observed-background support $K_v=V_v(1-\operatorname{dilate}_{5\times5}(M_v^{\mathrm{obj}}))$ and valid reference-hole support $V_rM_r^{\mathrm{hole}}$. H compares $13\times13$ Gaussian high-pass residuals with $\sigma=2$ pixels; filtering precedes masking and requires fully valid neighborhoods. The DGH weights are $(\lambda_g,\lambda_h,\lambda_a)=(1,1,0.01)$, and every optimized ablation retains the amplitude penalty.
Each branch starts independently from its saved starting model with zero increments and fresh Adam state. The 500 updates use learning rate $5\times10^{-4}$, moments $(0.9,0.999)$, Adam $\epsilon=10^{-15}$, and one scheduled training view plus the reference per update. The separate loss-normalization constant is $10^{-8}$; empty graph or masked terms contribute zero. Increments are written into DC coefficients and each stage retains its final checkpoint. The supplied implementation uses independent jobs on two RTX 4090 GPUs (24\,GB each), PyTorch 2.0, and CUDA 11.8.

\begin{table*}[!t]
 \centering
 \caption{\textbf{Settings accompanying the main-paper experiments.} The geometric and color stages have separate update budgets. Adam's numerical constant and the loss-normalization constant are distinct.}
 \label{tab:supp_settings}
 \small\setlength{\tabcolsep}{5pt}\renewcommand{\arraystretch}{1.09}
 \begin{tabularx}{\textwidth}{@{}p{.21\textwidth}X@{}}
 \toprule
 Component & Setting\\\midrule
 Data and evaluation & Inpaint360: 11 scenes, 414 test views, half resolution; 360-USID: 7 scenes, 230 test views, provided resolution; full-image, scene-equal aggregation.\\
 Masks & Dataset object masks; SAM 3 reference-hole mask; nearest-neighbor resizing when needed; threshold $>127$; fixed during optimization.\\
 Donor candidates & 8 nearest retained Gaussians; choose the nearest compatible candidate.\\
 Compatibility & $|\nu_i^\top\widehat n_j|>0.8$; plane gap $<\max(3s_j^{\max},10^{-3})$; spatial distance $<12s_j^{\max}$.\\
 Shape / color initialization & Donor scales and rotation; back-projected center retained; DC from $\operatorname{RGB2SH}(J)$; higher-order SH at $0.25$ of the donor's coefficients.\\
 Geometric budget & 3,000 updates; surface constraints activated after the first 500 updates.\\
 Selective displacements & $\mathcal O/\mathcal B/\mathcal N$: $0/0.1/1$ times the optimizer-proposed displacement; $\mathcal O$ protected from cloning, splitting, and pruning.\\
 Geometric image objective & $0.8\mathcal L_1^w+0.2\mathcal L_{1-\mathrm{SSIM}}^w$; fully valid $11\times11$ training SSIM windows; no factor of one half.\\
 Surface objective & Normal displacement weight $0.1$; normal-alignment weight $0.005$; fixed support planes; empty support contributes zero.\\
 Graph candidates & Up to 16 neighbors; farthest queried distance $h_i\geq10^{-6}$.\\
 Graph edges and weights & Bidirectional surface compatibility; length $\leq3\min(h_i,h_j)$; undirected edges involving a new Gaussian; $w_{ij}=\exp[-\|\mu_i-\mu_j\|^2/(2h_i h_j)]$.\\
 Color supervision & Observed-background and reference-hole RGB errors; background exclusion uses $5\times5$ object-mask dilation.\\
 High-pass reference term & $13\times13$ Gaussian kernel, $\sigma=2$ pixels; filtering before masking; fully valid filtering neighborhoods.\\
 Color objective weights & $\lambda_g=1$, $\lambda_h=1$, $\lambda_a=0.01$; the amplitude term is retained in every optimized color variant.\\
 Trainable color parameters & New-Gaussian DC increments only; zero initialization; retained nodes have zero increments; all other parameters and topology fixed.\\
 Color optimizer & Fresh Adam; 500 updates; learning rate $5\times10^{-4}$; $\beta=(0.9,0.999)$; Adam $\epsilon=10^{-15}$; one scheduled training view and the reference view per update.\\
 Loss normalization & $\epsilon=10^{-8}$; empty graph or masked supports contribute zero.\\
 Selection and framework & Final checkpoint at each stage; two RTX 4090 GPUs (24\,GB each) for independent jobs; PyTorch 2.0 and CUDA 11.8.\\
 \bottomrule
 \end{tabularx}
\end{table*}

\begin{table*}[!t]
 \centering
 \caption{\textbf{GraftGS optimization procedure.} Geometric component removals change the specified part of the first stage; color-objective ablations start independently from the same saved $\Theta^0$.}
 \label{tab:supp_algorithm}
 \small\setlength{\tabcolsep}{4pt}\renewcommand{\arraystretch}{1.13}
 \begin{tabular}{@{}p{1em}p{\dimexpr\textwidth-1em-2\tabcolsep\relax}@{}}
 \toprule
 & \textbf{Inputs:} posed training images, dataset object masks, a reconstructed scene, object-free reference $J$ and its camera, and the fixed reference-hole mask.\\
 \midrule
 1 & Prepare the retained scene, completed reference depth, and projected-image supervision. Keep the independently supplied reference as a separate input.\\
 2 & Back-project new centers within the undilated reference hole. Initialize DC colors from $J$. Match compatible retained donors, transfer scale and rotation where a match exists, and record the groups and fixed support planes.\\
 3 & For geometric updates $t=1,\ldots,3000$, optimize the weighted photometric objective and activate the surface objective after the first 500 updates. Apply optimizer-proposed displacements with $\eta_{\mathcal O}=0$, $\eta_{\mathcal B}=0.1$, and $\eta_{\mathcal N}=1$; preserve group identities and local support through topology changes.\\
 4 & Save the final geometric checkpoint $\Theta^0$. Freeze centers, covariances, opacity, higher-order SH, topology, and retained parameters. Construct the fixed surface graph using this model's geometry and support information.\\
 5 & Initialize the new-Gaussian color increments to zero and create a fresh Adam optimizer. For each of 500 color updates, render one scheduled training view and the reference view, evaluate the enabled D/G/H objectives plus $0.01\mathcal L_{\mathrm{amp}}$, and update only the DC increments.\\
 6 & Use zero contributions for empty surface support, graph, or masked loss terms. Retained graph nodes keep zero increments throughout color optimization.\\
 7 & Write the increments into DC coefficients and retain the final checkpoint. Evaluate the common test cameras and aggregate full-image metrics according to Eq.~\eqref{eq:supp_aggregation}.\\
 \bottomrule
 \end{tabular}
\end{table*}

\section{Per-Scene Results}
\label{sec:supp_scene_results}
Table~\ref{tab:inpaint360_per_scene} reports the Inpaint360 breakdown against GPGS, on which the scene-preparation pipeline is based. The reported GraftGS results improve all three full-image metrics in each of the eleven scenes. The largest PSNR gain is on \textit{fruits}, while \textit{redbull} shows a smaller PSNR gain together with lower LPIPS. This end-to-end comparison includes both preparation and Color Harmonization; it does not isolate the color stage.

Table~\ref{tab:usid_per_scene} provides GraftGS results for all seven 360-USID scenes, including PSNR, SSIM, and LPIPS. Table~\ref{tab:supp_benchmark_summary} gives the corresponding aggregate results for both datasets. Inpaint360 uses 11 scenes and 414 test views; 360-USID uses 7 scenes and 230 test views. All repeated results use the same values and precision as the main paper. The Mean row is the reported scene-equal aggregate, rather than a new average of the rounded scene entries.

\begin{table}[!t]
\centering
    \caption{\textbf{Per-scene comparison with GPGS on Inpaint360.}
    Full-image metrics; Mean weights scenes equally.
    $\uparrow$/$\downarrow$: higher/lower is better; better results are \textbf{bold}.}
    \label{tab:inpaint360_per_scene}
    \footnotesize
    \setlength{\tabcolsep}{2.5pt}
    \renewcommand{\arraystretch}{1.05}
    \begin{tabular}{llccc}
        \hline
        Scene & Method & PSNR $\uparrow$ & SSIM $\uparrow$ & LPIPS $\downarrow$ \\
        \hline
        fruits & GPGS & 17.50 & 0.7981 & 0.2891 \\
        \rowcolor{oursbg} & GraftGS & \textbf{26.41} & \textbf{0.8841} & \textbf{0.1387} \\
        doppelherz & GPGS & 27.19 & 0.8295 & 0.1774 \\
        \rowcolor{oursbg} & GraftGS & \textbf{28.42} & \textbf{0.8570} & \textbf{0.0992} \\
        toys & GPGS & 26.43 & 0.8306 & 0.1826 \\
        \rowcolor{oursbg} & GraftGS & \textbf{28.20} & \textbf{0.8463} & \textbf{0.1196} \\
        garden\_toys & GPGS & 19.02 & 0.7238 & 0.2147 \\
        \rowcolor{oursbg} & GraftGS & \textbf{22.87} & \textbf{0.7554} & \textbf{0.1373} \\
        bag & GPGS & 24.52 & 0.7733 & 0.2510 \\
        \rowcolor{oursbg} & GraftGS & \textbf{26.66} & \textbf{0.8243} & \textbf{0.1525} \\
        car & GPGS & 20.95 & 0.7281 & 0.2147 \\
        \rowcolor{oursbg} & GraftGS & \textbf{23.22} & \textbf{0.7697} & \textbf{0.1367} \\
        cone\_red & GPGS & 19.98 & 0.7105 & 0.2045 \\
        \rowcolor{oursbg} & GraftGS & \textbf{20.24} & \textbf{0.7180} & \textbf{0.1413} \\
        cone\_yellow & GPGS & 24.97 & 0.7732 & 0.2524 \\
        \rowcolor{oursbg} & GraftGS & \textbf{25.33} & \textbf{0.7777} & \textbf{0.1669} \\
        cube & GPGS & 20.03 & 0.7733 & 0.2510 \\
        \rowcolor{oursbg} & GraftGS & \textbf{22.58} & \textbf{0.8647} & \textbf{0.1064} \\
        redbull & GPGS & 22.86 & 0.7011 & 0.2024 \\
        \rowcolor{oursbg} & GraftGS & \textbf{23.05} & \textbf{0.7128} & \textbf{0.1625} \\
        truck & GPGS & 24.75 & 0.8736 & 0.1550 \\
        \rowcolor{oursbg} & GraftGS & \textbf{26.49} & \textbf{0.8927} & \textbf{0.1101} \\
        \hline
        \rowcolor{refbg} Mean & GPGS & 22.56 & 0.7741 & 0.2177 \\
        \rowcolor{oursbg} & GraftGS & \textbf{24.86} & \textbf{0.8093} & \textbf{0.1338} \\
        \hline
    \end{tabular}
\end{table}

\begin{table}[!t]
\centering
\caption{\textbf{Per-scene results of GraftGS on 360-USID.} Full-image metrics; Mean weights scenes equally.}
\label{tab:usid_per_scene}
\footnotesize
\setlength{\tabcolsep}{5pt}
\renewcommand{\arraystretch}{1.08}
\begin{tabular}{lrrr}
\toprule
Scene & PSNR $\uparrow$ & SSIM $\uparrow$ & LPIPS $\downarrow$\\
\midrule
cookie & 19.03 & 0.7152 & 0.1631\\
cone & 18.93 & 0.5317 & 0.1706\\
newcone & 20.44 & 0.4238 & 0.2338\\
carton & 19.41 & 0.4787 & 0.3271\\
plant & 18.19 & 0.5422 & 0.2706\\
skateboard & 18.62 & 0.4532 & 0.3076\\
sunflower & 26.01 & 0.8699 & 0.1223\\
\midrule
\rowcolor{oursbg} Mean & \textbf{20.09} & \textbf{0.5735} & \textbf{0.2279}\\
\bottomrule
\end{tabular}
\end{table}

\begin{table}[!t]
\centering
\caption{\textbf{Benchmark summary corresponding to the main paper.} The GPGS and GraftGS rows reproduce the full-image, scene-equal results in Table~\ref*{tab:overall_comparison}; the decimal precision is unchanged.}
\label{tab:supp_benchmark_summary}
\footnotesize\setlength{\tabcolsep}{3pt}\renewcommand{\arraystretch}{1.08}
\begin{tabular}{llrrr}
\toprule
Dataset & Method & PSNR $\uparrow$ & SSIM $\uparrow$ & LPIPS $\downarrow$\\\midrule
Inpaint360 & GPGS & 22.56 & 0.7741 & 0.2177\\
 & GraftGS & \textbf{24.86} & \textbf{0.8093} & \textbf{0.1338}\\
360-USID & GPGS & 18.49 & 0.4873 & 0.3249\\
 & GraftGS & \textbf{20.09} & \textbf{0.5735} & \textbf{0.2279}\\
\bottomrule
\end{tabular}
\end{table}

\section{Extended Ablations and Controlled Analyses}
\label{sec:additional_controls}
\subsection{Geometric Components Before and After Color Harmonization}
\label{sec:supp_geometry_controls}
We expand the geometric ablations in Table~\ref*{tab:geometry_ablation} of the main paper by showing each variant before and after Color Harmonization on the same two datasets. Each variant uses 3,000 geometric updates and then 500 color updates with the full objective. The before-color model is that variant's own geometric endpoint; the graph is built from this endpoint and remains fixed during its color stage.

Removing Shape Inheritance changes only the scale and rotation initialization while retaining donor matching, support planes, and the geometric objective. Removing surface constraints disables the surface objective. Removing selective updates disables the $\mathcal O/\mathcal B/\mathcal N$ update restrictions. These geometric changes affect both the rendered shape and the graph used by the subsequent color stage, so the comparison measures their combined effect.
\begin{table}[!t]
\centering
    \caption{\textbf{Geometric ablations before and after Color Harmonization.}
    Before: each variant's own geometrically adapted model; After: the same model after 500 Color Harmonization updates with the full objective (as in Table~\ref*{tab:geometry_ablation}).
    Best results are \textbf{bold}.}
    \label{tab:geometry_before_after_control}
    \footnotesize
    \setlength{\tabcolsep}{2pt}
    \renewcommand{\arraystretch}{1.1}
    \begin{tabular}{lcccc}
        \hline
        \multicolumn{5}{c}{Inpaint360} \\
        \hline
        & \multicolumn{2}{c}{Before} & \multicolumn{2}{c}{After} \\
        \cline{2-3}\cline{4-5}
        Variant & PSNR $\uparrow$ & LPIPS $\downarrow$ & PSNR $\uparrow$ & LPIPS $\downarrow$ \\
        \hline
        \shortstack[l]{w/o Shape\\Inheritance} & 21.32 & 0.1683 & 23.75 & 0.1428 \\
        \shortstack[l]{w/o Surface\\Constraints} & 21.93 & 0.1603 & 24.01 & 0.1407 \\
        \shortstack[l]{w/o Selective\\Updates} & 22.01 & 0.1694 & 23.90 & 0.1393 \\
        \rowcolor{oursbg}
        GraftGS & \textbf{22.53} & \textbf{0.1569} & \textbf{24.86} & \textbf{0.1338} \\
        \hline
        \\[-0.5ex]
        \multicolumn{5}{c}{360-USID} \\
        \hline
        & \multicolumn{2}{c}{Before} & \multicolumn{2}{c}{After} \\
        \cline{2-3}\cline{4-5}
        Variant & PSNR $\uparrow$ & LPIPS $\downarrow$ & PSNR $\uparrow$ & LPIPS $\downarrow$ \\
        \hline
        \shortstack[l]{w/o Shape\\Inheritance} & 17.59 & 0.2894 & 19.02 & 0.2498 \\
        \shortstack[l]{w/o Surface\\Constraints} & 17.86 & 0.2798 & 19.12 & 0.2475 \\
        \shortstack[l]{w/o Selective\\Updates} & 17.33 & 0.2831 & 18.29 & 0.2523 \\
        \rowcolor{oursbg}
        GraftGS & \textbf{18.39} & \textbf{0.2785} & \textbf{20.09} & \textbf{0.2279} \\
        \hline
    \end{tabular}
\end{table}

\paragraph{Correspondence to the main results.}
The After columns reproduce the geometric-ablation results in the main paper. The Full Before entries match the $\Theta^0$ row of the color-loss ablation. The reported results rank the full configuration first before and after Color Harmonization; color refinement improves each geometric variant without changing its geometry or reversing this ranking. Figure~\ref*{fig:ablation_vis} (top) in the main paper shows the corresponding final-rendering comparison.

\subsection{Color Objectives and Graph-Regularization Target}
\label{sec:supp_graph_target}
The color variants share the same $\Theta^0$, trainable new-Gaussian DC coefficients, seed, camera schedule, and 500-update budget. D combines observed-background and reference-hole photometric supervision; G couples color increments on the fixed surface graph; H matches reference high-pass details. All optimized variants retain the amplitude penalty with $\lambda_a=0.01$. G alone is omitted because zero-initialized increments give zero graph and amplitude gradients.
\begin{table}[!t]
\centering
\caption{\textbf{Color-loss results corresponding to the main paper.} Values reproduce Table~\ref*{tab:appearance_ablation}. D, G and H have the same definitions; DGH-Abs changes the graph target to absolute RGB-equivalent DC colors. The optimized branches each use 500 updates; $\Theta^0$ uses none.}
\label{tab:supp_color_losses}
\footnotesize\setlength{\tabcolsep}{3pt}\renewcommand{\arraystretch}{1.08}
\begin{tabular}{lrrrr}
\toprule
 & \multicolumn{2}{c}{Inpaint360} & \multicolumn{2}{c}{360-USID}\\
Variant & PSNR $\uparrow$ & LPIPS $\downarrow$ & PSNR $\uparrow$ & LPIPS $\downarrow$\\\midrule
$\Theta^0$ & 22.53 & 0.1569 & 18.39 & 0.2785 \\
D & 23.81 & 0.1451 & 19.08 & 0.2503 \\
H & 23.81 & 0.1456 & 19.24 & 0.2503 \\
DG & 24.51 & 0.1391 & 19.62 & 0.2404 \\
DH & 24.55 & 0.1390 & 19.68 & 0.2499 \\
GH & 24.51 & 0.1397 & 19.64 & 0.2325 \\
DGH-Abs & 24.73 & 0.1359 & 19.89 & 0.2307 \\
DGH & \textbf{24.86} & \textbf{0.1338} & \textbf{20.09} & \textbf{0.2279} \\
\bottomrule
\end{tabular}
\end{table}

\paragraph{Reported color-loss comparison.}
The complete DGH objective has the best reported PSNR and LPIPS on both datasets. D-to-DGH measures the joint addition of G and H; DG-to-DGH and DH-to-DGH compare adding H and G, respectively. DGH-Abs changes the graph target to absolute DC colors while retaining the other objectives and the same nominal graph weight. Its reported scores are lower in PSNR and higher in LPIPS than DGH on both datasets. Figure~\ref*{fig:ablation_vis} (bottom) in the main paper shows $\Theta^0$, D, DGH-Abs, and DGH for the same scene and view.

\begin{figure*}[!t]
 \centering
 \includegraphics[width=\textwidth]{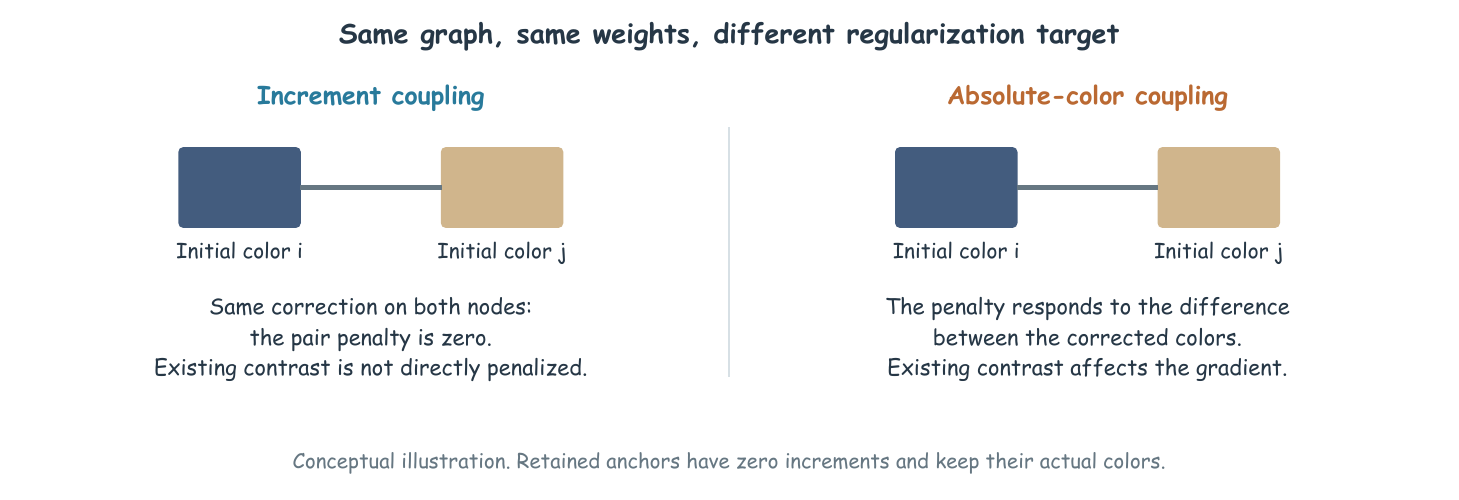}
 \caption{\textbf{Increment versus absolute-color coupling.} A conceptual comparison on the same edge. The increment objective coordinates corrections without directly penalizing existing color contrast. The absolute-color objective also responds to that contrast. This is an explanatory diagram, not a rendering or a measured result.}
 \label{fig:supp_graph_targets}
\end{figure*}

\paragraph{Why the graph targets differ.}
Let $c_i^0$ be the RGB-equivalent DC color at $\Theta^0$ and $\delta_i$ its learned increment. On the same undirected edges $\mathcal E$ and weights $w_{ij}$, define $Z=3\sum_{(i,j)\in\mathcal E}w_{ij}+\epsilon$. The two objectives are
\begin{align}
 \mathcal L_G^{\mathrm{inc}}&=\frac{1}{Z}\sum_{(i,j)\in\mathcal E}w_{ij}\|\delta_i-\delta_j\|_2^2,\label{eq:supp_increment_graph}\\
 \mathcal L_G^{\mathrm{abs}}&=\frac{1}{Z}\sum_{(i,j)\in\mathcal E}w_{ij}
 \|(c_i^0-c_j^0)+(\delta_i-\delta_j)\|_2^2.\label{eq:supp_absolute_graph}
\end{align}
The absolute-color objective contains both the existing color difference and the correction difference. Expanding a pair contribution makes the distinction explicit:
\begin{equation}
 \|\Delta c^0+\Delta\delta\|^2
 =\|\Delta\delta\|^2+2\langle\Delta c^0,\Delta\delta\rangle+\|\Delta c^0\|^2.
\end{equation}
Although the last term is constant during optimization, the cross term changes the gradient. Equal corrections have zero increment penalty even when the original colors differ. Figure~\ref{fig:supp_graph_targets} illustrates this distinction without asserting an empirical outcome.

\paragraph{Retained anchors and interpretation.}
Retained nodes keep zero increments in both variants, but their actual initial DC colors remain part of the absolute-color objective. Thus, increment coupling can assign similar corrections to neighbors with distinct texture colors without directly penalizing their original contrast. Equal graph weights need not produce equal effective regularization strength. The fixed-weight comparison in the main paper evaluates the reported setting; it does not establish behavior across an unreported weight sweep.

\subsection{Matched-Reference Control}
\label{sec:supp_matched_refinement}
The matched-reference experiment in Table~\ref*{tab:matched_color_refinement} of the main paper uses independently prepared GPGS-$J$ and GraftGS models. GPGS-$J$ uses the same reference $J$, masks, and training/test split from scene preparation onward, without Shape Inheritance or Geometric Adaptation. It is distinct from the GPGS baseline in the main comparison table.

For each starting model, independent D and DGH branches start from the same saved model and receive 500 color updates. DGH is not initialized from the D endpoint. Only new-Gaussian DC coefficients are optimized; geometry and retained parameters remain fixed. Each model uses its own geometry and graph under the same compatibility rules.
\begin{table*}[!t]
\centering
\caption{\textbf{Matched-reference results corresponding to the main paper.} Values reproduce Table~\ref*{tab:matched_color_refinement}. GPGS-$J$ and GraftGS have independently prepared starting models. None denotes their respective starting model; D and DGH independently refine that starting model for 500 updates.}
\label{tab:supp_matched_models}
\small\setlength{\tabcolsep}{5pt}\renewcommand{\arraystretch}{1.08}
\begin{tabular}{llrrrr}
\toprule
 & & \multicolumn{2}{c}{Inpaint360} & \multicolumn{2}{c}{360-USID}\\
Starting model & Loss & PSNR $\uparrow$ & LPIPS $\downarrow$ & PSNR $\uparrow$ & LPIPS $\downarrow$\\\midrule
GPGS-$J$ & None & 22.45 & 0.1638 & 17.92 & 0.2800 \\
GPGS-$J$ & D & 23.58 & 0.1427 & 18.61 & 0.2564 \\
GPGS-$J$ & DGH & 24.52 & 0.1392 & 19.68 & 0.2375 \\
GraftGS & None & 22.53 & 0.1569 & 18.39 & 0.2785 \\
GraftGS & D & 23.81 & 0.1451 & 19.08 & 0.2503 \\
GraftGS & DGH & \textbf{24.86} & \textbf{0.1338} & \textbf{20.09} & \textbf{0.2279} \\
\bottomrule
\end{tabular}
\end{table*}

The reported DGH results favor GraftGS on both datasets. The comparison is not uniformly favorable under every objective: with D alone, GPGS-$J$ has lower Inpaint360 LPIPS (0.1427 versus 0.1451). Since the independently prepared models differ in both geometry and appearance, the matched-color-budget comparison measures their combined upstream contribution, rather than a geometry-only effect.

\section{Additional Qualitative Results and Multi-View Rendering}
\label{sec:supp_qualitative}
\begin{figure*}[!t]
 \centering
 \includegraphics[width=\textwidth,height=.85\textheight,keepaspectratio]{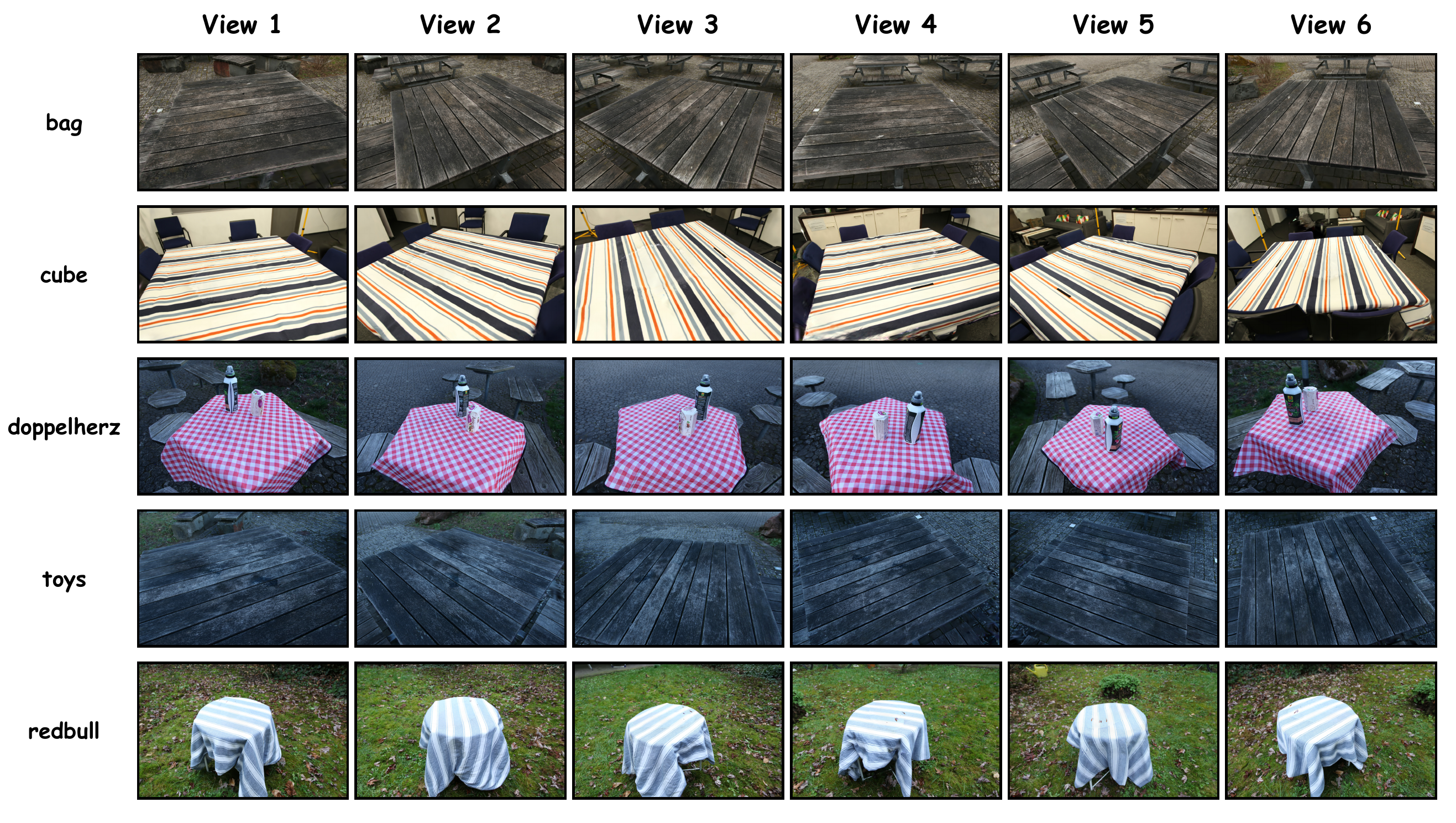}
 \caption{\textbf{Six viewpoints of five Inpaint360 scenes.} Each row shows native RGB renderings of one selected scene from six registered camera positions, ordered around the scene. Views are selected for broad directional coverage and visibility of the completed region. The columns indicate view order; camera spacing is scene-specific.}
 \label{fig:supp_novelviews}
\end{figure*}

\begin{figure*}[p]
 \centering
 \includegraphics[width=\textwidth,height=.88\textheight,keepaspectratio]{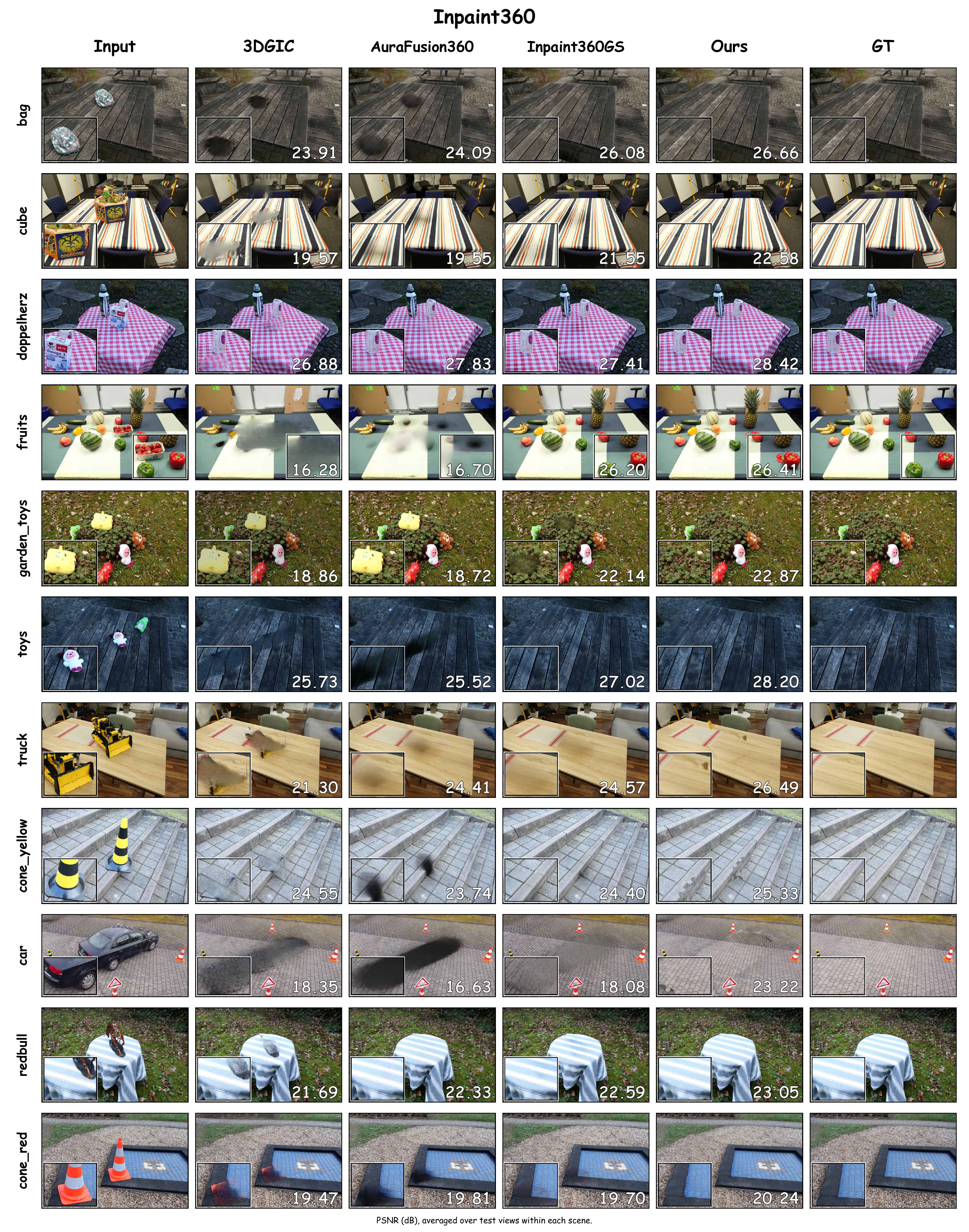}
 \caption{\textbf{Qualitative comparisons on all eleven Inpaint360 scenes.} Columns: Input, 3DGIC, AuraFusion360, Inpaint360GS, GraftGS (Ours), and GT. Rows use matched test cameras and enlarged regions; GT is the corresponding test image. Numbers are reported scene-average full-image PSNR (dB), not frame or inset scores. The twelve labels for \textit{car}, \textit{redbull}, and \textit{cone\_red} reproduce main-paper Figure~\ref*{fig:qualitative_comparison}. For all four methods, scene-equal PSNR averages agree with main-paper Table~\ref*{tab:overall_comparison} at its reported precision.}
 \label{fig:supp_inpaint360}
 \label{fig:supp_global}
\end{figure*}

\begin{figure*}[p]
 \centering
 \includegraphics[width=\textwidth,height=.88\textheight,keepaspectratio]{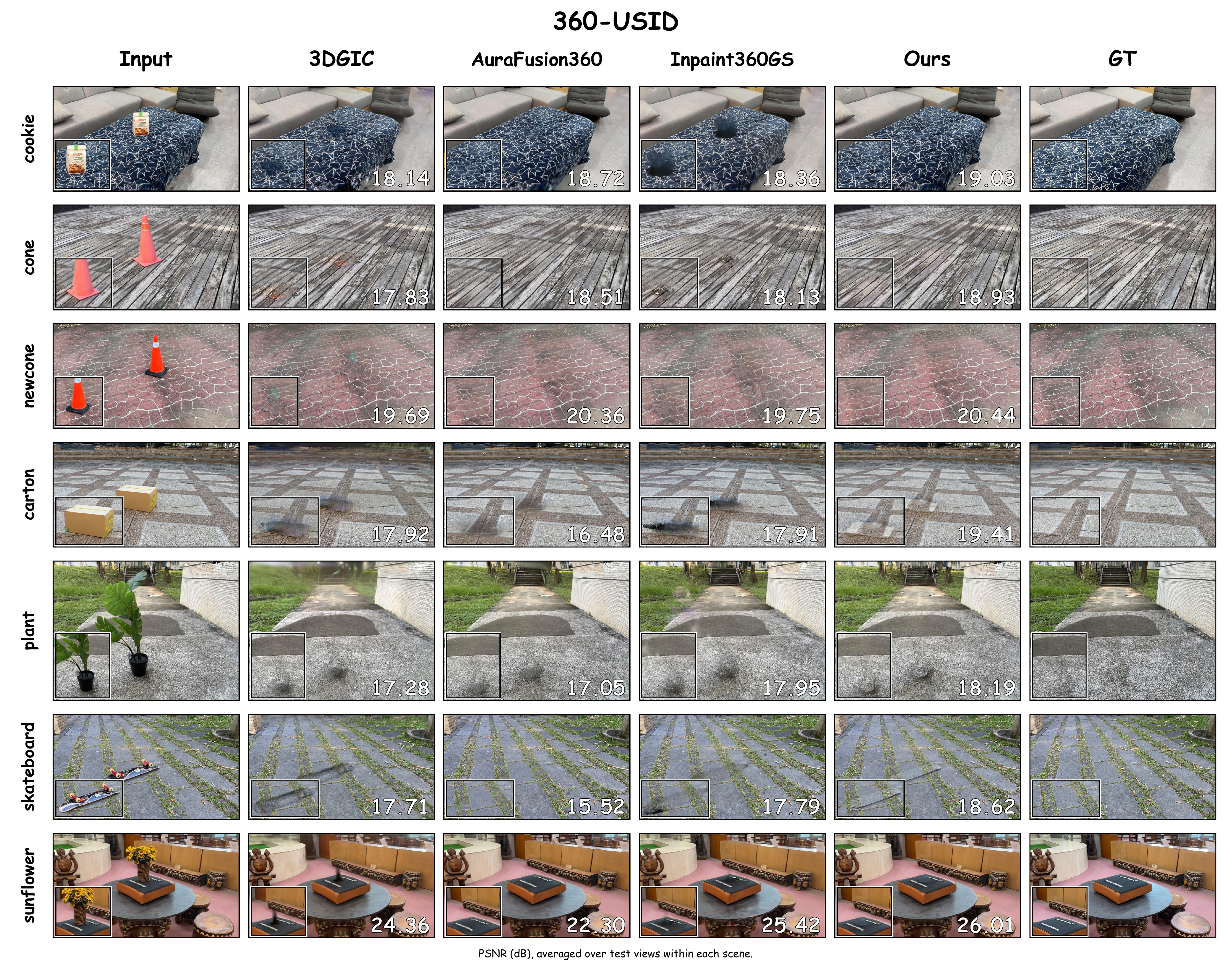}
 \caption{\textbf{Qualitative comparisons on all seven 360-USID scenes.} Columns follow Figure~\ref{fig:supp_inpaint360}; each row uses the same test camera and matched enlarged regions, with its corresponding ground-truth image. Numbers are full-image PSNR (dB), averaged over test views within each scene, not individual-frame or inset scores. The twelve labels for \textit{cookie}, \textit{cone}, and \textit{newcone} reproduce main-paper Figure~\ref*{fig:qualitative_comparison}. For all four methods, scene-equal PSNR averages agree with main-paper Table~\ref*{tab:overall_comparison} at its reported precision.}
 \label{fig:supp_usid}
\end{figure*}

Figures~\ref{fig:supp_inpaint360} and~\ref{fig:supp_usid} extend the qualitative comparison to all eleven Inpaint360 scenes and all seven 360-USID scenes. Each row uses the same test camera across methods, with matched regions enlarged for closer inspection. Input denotes the pre-removal Gaussian rendering; GT is the ground-truth image for the same test camera. PSNR labels for scenes shared with main-paper Figure~\ref*{fig:qualitative_comparison} match its values. Numbers are full-image PSNR (dB), averaged over test views within each scene, not individual-frame or inset scores.

\newpage
\paragraph{Completion quality across scenes.}
The Inpaint360 panels show background continuation across table boards, striped cloth, paving, and mat structure. The enlarged regions make local transitions and remaining artifacts easier to inspect, including a small residual patch in \textit{truck}.

\paragraph{360-USID comparisons.}
Figure~\ref{fig:supp_usid} covers indoor and outdoor scenes with patterned cloth, wooden boards, and paving. The panels show the continued board structure in \textit{cone} and object removal in \textit{sunflower}. Fine patterns in \textit{cookie} and \textit{newcone} are not reproduced exactly, and residual shading remains in \textit{plant}. Shadows outside the edited region may persist; jointly editing them remains future work.

\paragraph{Multi-view appearance across Inpaint360.}
Figure~\ref{fig:supp_novelviews} shows six registered viewpoints per scene to inspect texture continuation, surface boundaries, and remaining view-dependent artifacts.

\begin{figure*}[p]
 \centering
 \includegraphics[width=\textwidth,height=.82\textheight,keepaspectratio]{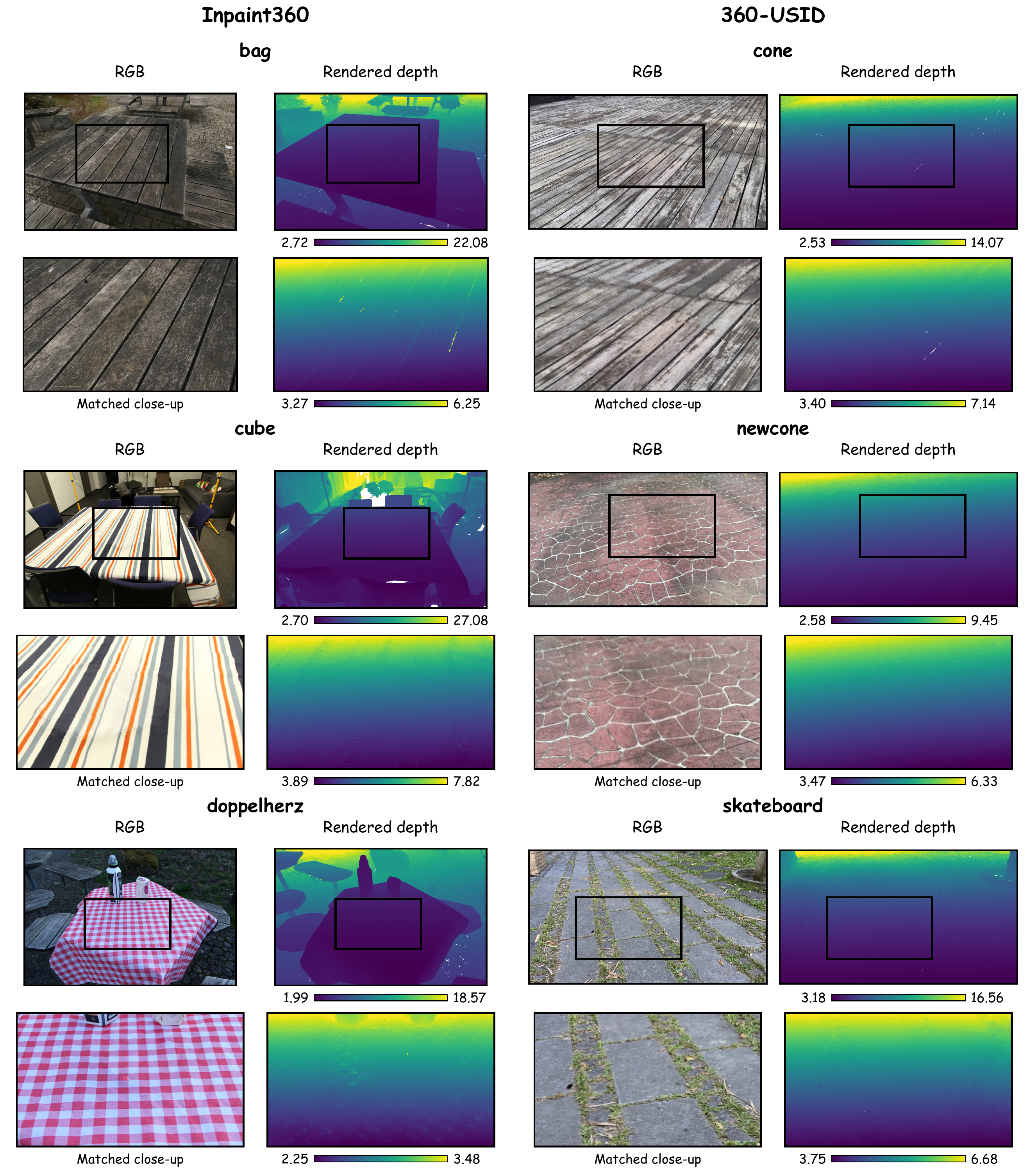}
 \caption{\textbf{Native RGB and rendered depth on both datasets.} Left: Inpaint360; right: 360-USID. Each scene block pairs RGB and median depth from the same camera, with matched close-ups below. Median depth is the position at which accumulated ray opacity reaches 0.5. Each full map and close-up uses its own 1st--99th-percentile valid-depth range, shown by the colorbar below it; out-of-range values saturate. White denotes opacity below 0.5 or invalid depth. Colors must be read against their own scales. Values use scene-specific reconstruction units, not calibrated distances comparable across scenes.}
 \label{fig:supp_depth_stages}
\end{figure*}

\paragraph{Rendered depth across both datasets.}
Figure~\ref{fig:supp_depth_stages} pairs RGB and median depth for three scenes per dataset.

\end{document}